\documentclass[11pt]{article}
\usepackage[letterpaper,top=0.82in,bottom=0.82in,left=0.92in,right=0.92in]{geometry}
\usepackage[T1]{fontenc}
\usepackage{lmodern,microtype,amsmath,amssymb,booktabs,tabularx,array,graphicx,natbib,xcolor}
\usepackage[font=small,labelfont=bf]{caption}
\usepackage{placeins,xurl,needspace}
\usepackage[colorlinks=true,linkcolor=black,citecolor=blue!45!black,urlcolor=blue!45!black]{hyperref}
\usepackage{fancyhdr}
\renewcommand{\arraystretch}{1.14}

\title{\vspace{-1.4em}\bfseries From Diagnosis to Repair:\\ An Empirical Study of Weight-Space Programming}
\author{%
    Fabian Schmeisser\textsuperscript{1,2,*},\quad
    Nauman Riaz\textsuperscript{1,2},\quad
    Khola Naseem\textsuperscript{1,2}\\[0.15em]
    Nabeel Khalid\textsuperscript{1,2},\quad
    Andreas Dengel\textsuperscript{1,2},\quad
    Sheraz Ahmed\textsuperscript{2}\\[0.65em]
    \normalsize\textsuperscript{1} RPTU University Kaiserslautern-Landau, Germany\\[0.15em]
    \normalsize\textsuperscript{2} German Research Center for Artificial Intelligence (DFKI), Kaiserslautern, Germany\\[0.35em]
    \small\textsuperscript{*}Corresponding author: \href{mailto:fabian.schmeisser@dfki.de}{\nolinkurl{fabian.schmeisser@dfki.de}}%
}
\date{December 9, 2026}
\hypersetup{pdftitle={From Diagnosis to Repair: An Empirical Study of Weight-Space Programming},pdfauthor={Fabian Schmeisser, Nauman Riaz, Khola Naseem, Nabeel Khalid, Andreas Dengel, Sheraz Ahmed},pdfsubject={Empirical evaluation of direct neural-network weight repair},pdfkeywords={weight-space programming, large language models, neural network repair, weight editing, model adaptation}}

\begin{document}
\maketitle\thispagestyle{plain}
\begin{abstract}
Weight-space programming (WSP) involves the direct manipulation of neural network parameters, with large language models (LLMs) offering new possibilities for automating this process. In this work, we investigate the capabilities of current LLMs to repair neural networks without gradient-based training. We evaluate GPT-6 Astra and three open-weight LLMs on MNIST and Fashion-MNIST classifiers with deliberately introduced parameter faults and training-induced deficiencies, varying the information available to the LLMs and the parameters they are permitted to modify. Our results demonstrate that LLMs can reverse parameter faults and construct effective repair strategies even without explicitly identifying the underlying cause of a deficiency. Astra achieves the largest average performance gains on class-imbalanced classifiers when all parameters are editable. When bias adjustments are prohibited, targeted fine-tuning achieves comparable results, with both approaches improving test balanced accuracy by approximately 3.6 percentage points across nine severely undersampled classifiers. Output-layer modifications dominate among evaluated candidates and account for 146 of 147 accepted repairs. These findings highlight the potential of WSP for autonomous repair strategy discovery and motivate further research into the deliberate modification of learned representations.
\end{abstract}

\section{Introduction}

Weight-space programming (WSP) involves the direct inspection, construction, and modification of neural network parameters to implement desired computations or alter network behavior. Recent advances in large language models (LLMs) offer new possibilities for automating this process. In LLM-based WSP, the LLM, referred to as the \textit{editor}, is given access to the parameters of another neural network, the \textit{target model}, and can write and execute code to analyze or modify them. Recent work by \citet{takehi2026sparks} demonstrates the potential of this approach, ranging from constructing small neural networks that implement game-playing policies to improving the performance of a pretrained language model through direct weight modifications.

The ability to modify neural networks in this way could have significant implications for the development and maintenance of machine learning models. When a particular weakness is identified, an editor could determine which parameters to modify and construct a targeted intervention without requiring conventional retraining. This would be particularly attractive for large neural networks, for which full-model adaptation can be computationally expensive \citep{hu2022lora}, and the original training data may no longer be available. Beyond model repair and adaptation, the ability to reason about network parameters and their functional contributions could provide new avenues for investigating learned representations.

However, directly modifying the parameters of a trained neural network presents a substantial challenge. Unlike conventional software, learned computations are not expressed through explicit instructions that can readily be inspected and rewritten. Instead, network behavior emerges from the interaction of numerous parameters, and even functionally equivalent networks can exhibit substantially different parameter configurations \citep{ainsworth2023git}. While an LLM may possess extensive knowledge about the task performed by a target model, relating this knowledge to the computations implemented by that particular network presents a separate challenge.

Given the novelty of WSP, several fundamental questions about its capabilities remain open. How reliably can LLMs identify and repair different types of deficiencies? What information do they require to formulate effective parameter modifications? Do these capabilities extend to smaller, locally executable LLMs, or do they primarily emerge in powerful frontier models? Finally, how does autonomous weight editing compare with deterministic numerical repair methods?

In this work, we investigate these questions using neural networks trained on MNIST and Fashion-MNIST. We deliberately focus on simple architectures and well-understood classification tasks, allowing us to introduce controlled deficiencies and analyze the resulting parameter modifications in detail. We study both faults introduced by directly modifying trained networks and deficiencies arising from incomplete training data. Across our experiments, we vary the information disclosed in the prompt, the availability of labeled examples and performance feedback, and the parameters that the editor is permitted to modify. The study comprises 629 editing sessions across several experimental configurations, involving GPT-6 Astra and three open-weight LLMs from the Gemma and Qwen families. Our investigation focuses on direct parameter modifications without gradient-based training by the editor.

Our experiments demonstrate that LLMs can identify and exactly reverse certain parameter faults, as well as construct effective numerical interventions that compensate for deficiencies introduced during training. An analysis of the editors' diagnoses reveals an important distinction between identifying undesirable behavior and determining its underlying cause. Many successful repairs are achieved without an explicit identification of the causal deficiency. Furthermore, despite allowing modifications throughout the target network, 146 of 147 accepted repairs affect only the output layer. This pattern is already apparent among the candidates constructed and evaluated by the editors.

By analyzing the mathematical operations performed during editing, we investigate which principles account for the effectiveness of these interventions. Astra achieves larger average performance gains than the evaluated numerical alternatives on undersampled classifiers with unrestricted editing permissions. When biases are frozen, however, much of its repair performance can be reproduced through appropriate parameter selection and control of the update magnitude. Several numerical repair strategies derived from editor interventions also transfer successfully to independently trained networks and previously uninvestigated classes.

Our analysis of unsuccessful repairs further reveals that identifying a suitable intervention is only one component of effective weight-space programming. Editors may fail to implement a proposed modification correctly, overlook its adverse effects on other classes, or submit an unsuitable candidate despite having previously identified an acceptable one.

Through this study, we provide an empirical characterization of the capabilities and limitations of current weight-space programming approaches. By connecting repair performance to the underlying numerical interventions, their information requirements, and the reliability of their execution, we establish a foundation for understanding when and how LLMs can effectively modify trained neural networks.

\section{Related Work}

\paragraph{Weight-Space Programming.}
Following the initial demonstrations by \citet{takehi2026sparks}, LLM-based weight-space programming has rapidly emerged as a research direction, with much of the existing literature currently available as preprints. Early investigations have focused on the ability of LLMs to interpret network parameters, construct neural networks from scratch, and modify trained networks to achieve a desired behavior \citep{takehi2026sparks,goworek2026replicating,marasini2026weightbench,aluguvelly2026repair}. While these studies demonstrate promising capabilities, their results also indicate that the effectiveness of WSP depends considerably on the nature of the task. \citet{goworek2026replicating}, for instance, reproduce the construction of game-playing networks but observe substantially weaker performance when generating classifiers for handwritten digit recognition. They also report limitations in the capabilities of open-weight LLMs. \citet{marasini2026weightbench} introduce WeightBench, a benchmark covering a range of tasks related to weight interpretation, construction, repair, and compression.

Recent studies have increasingly investigated the conditions under which successful weight editing is possible. \citet{aluguvelly2026repair} demonstrates that numerical traces introduced during parameter corruption can provide important clues for the identification and reversal of faults. \citet{li2026deployment} and \citet{faro2026bench} further investigate the diagnosis and repair of faults in pretrained networks, highlighting the importance of the available information and the structure of the underlying corruption. \citet{ropinski2026training} explore how the training procedure of a target model can influence its suitability for subsequent weight-space programming. Other approaches, such as WeightLoop \citep{li2026weightloop} and WeightCode \citep{li2026weightcode}, investigate the generation of reusable parameter-editing programs, extending WSP toward persistent model adaptation and the acquisition of new capabilities. Recent applications of WSP also investigate the repair and adaptation of infrastructure segmentation networks and robot foundation models \citep{ajmal2026weights2fix,coelho2026robot}.

Given the early stage of WSP research, we consider a systematic investigation of its fundamental capabilities particularly valuable. We therefore study compact, conventionally trained neural networks on established classification benchmarks, providing a controlled setting in which individual parameter modifications and their effects can be analyzed in detail. Alongside a proprietary frontier LLM, we investigate smaller, locally executable open-weight LLMs to assess how their weight-editing capabilities differ in practice.

\paragraph{Neural Network Repair and Adaptation.}
The modification of neural network parameters to achieve specific behavioral changes has been studied extensively prior to the emergence of LLM-based WSP. Constraint-based repair methods formulate parameter modifications as optimization problems that satisfy predefined behavioral requirements \citep{usman2021nnrepair,sotoudeh2021provable,tao2023aprnn}, while search-based approaches identify and modify subsets of parameters associated with undesirable behavior \citep{sohn2023arachne}. The use of LLMs for fault localization and repair in deep learning systems has also been explored by \citet{kim2025fault}. In the context of language models, approaches such as ROME and MEMIT employ structured analytical weight updates to modify learned factual associations \citep{meng2022rome,meng2023memit}. \citet{hase2023localization} further highlight that identifying the location of a particular computation and determining an effective intervention are distinct problems.

Of particular relevance to our investigation are methods that adapt a classifier while preserving its learned feature representations. \citet{menon2021longtail} address class imbalance through logit adjustment, while \citet{kang2020decoupling} demonstrate the effectiveness of decoupling representation learning from classifier training in long-tailed recognition. Similarly, \citet{kirichenko2023last} show that retraining only the final classification layer can substantially improve robustness to spurious correlations. These findings establish that targeted modifications of a relatively small subset of parameters can effectively address certain deficiencies in trained classifiers. They also motivate the use of bias adjustments, weight rescaling, and classifier fine-tuning as numerical references in our investigation.

Together, these research directions provide a basis for evaluating the capabilities of WSP. Our study investigates whether LLMs can independently identify, formulate, and implement suitable repair strategies, how the resulting interventions compare with deterministic numerical repair methods, and to what extent strategies constructed by LLMs can be translated into reusable repair procedures.

\section{Experimental Protocol}
\label{sec:setup}
\subsection{Target Models and Deficiencies}
\label{sec:target_models}

We conduct our experiments on MNIST \citep{lecun1998gradient} and Fashion-MNIST \citep{xiao2017fashion}, two established image classification benchmarks consisting of ten classes of $28 \times 28$ grayscale images. Both datasets provide 60,000 training and 10,000 test images. From the original training partition, we reserve 20 labeled images per class to form a separate \textit{repair set}, which serves as a limited source of labeled examples for the editor. The remaining images are divided into training and validation sets using an approximately 90:10 split. The official test sets are reserved for the final evaluation of the repaired networks.

We employ three network architectures of varying complexity: a small multilayer perceptron (MLP) with one hidden layer of 32 units, a larger MLP with two hidden layers of 256 and 128 units, and a convolutional neural network (CNN) with two convolutional layers of 8 and 16 channels. The architectures comprise 25,450, 235,146, and 9,098 trainable parameters, respectively. Their relatively small size facilitates the inspection of individual parameter modifications, while the inclusion of convolutional layers allows us to investigate weight editing across different architectural components.

To investigate the repair capabilities of LLMs, we introduce two fundamentally different types of deficiencies. The first consists of parameter faults introduced by directly modifying a trained network. Since these modifications are reversible, they provide a controlled setting in which we can assess whether an editor is capable of identifying and undoing a specific parameter fault.

The second type consists of deficiencies introduced during training by selectively reducing the availability or diversity of training examples. In these cases, the resulting deficiency may be distributed across multiple layers of the network, and there is no predefined parameter modification that reverses it. These scenarios allow us to investigate whether editors can improve capabilities that the network has only partially acquired during training.

Table~\ref{tab:target_conditions} summarizes the target-model conditions used throughout our investigation.

\begin{table}[t]
    \centering
    \caption{Target-model conditions used to investigate weight-space repair. 
    BIAS and SWAP introduce faults into trained networks, whereas US10, US1, 
    and ROTATE introduce deficiencies during training.}
    \label{tab:target_conditions}
    \small
    \begin{tabular}{@{}lp{0.80\linewidth}@{}}
        \toprule
        \textbf{Condition} & \textbf{Description} \\
        \midrule
        BASE & Reference model trained on the complete training set without 
        introducing a deficiency. \\
        BIAS & Reduce the output bias of one class by 3. \\
        SWAP & Exchange the output weight vectors and corresponding biases 
        of two classes. \\
        US10 & Retain only 10\% of the training examples belonging to one class. \\
        US1 & Retain only 1\% of the training examples belonging to one class. \\
        ROTATE & Exclude one class from rotation augmentation within 
        $\pm 60^{\circ}$ during training. \\
        \bottomrule
    \end{tabular}
\end{table}

We primarily use the classes Seven and Ankle boot for the MNIST and Fashion-MNIST experiments, respectively. Additionally, we investigate undersampling of the Pullover class in Fashion-MNIST. For SWAP, we exchange the classes Seven and Nine in MNIST and Sneaker and Ankle boot in Fashion-MNIST. During undersampling, all training examples belonging to the remaining classes are retained. For ROTATE, a corresponding reference model is trained with rotation augmentation applied to all classes.

For standard network training, we use Adam \citep{kingma2015adam} with a learning rate of $10^{-3}$, a batch size of 256, and cross-entropy loss. The small MLP and CNN are trained for seven epochs, and the larger MLP for five epochs. We select the checkpoint achieving the highest validation accuracy. To investigate the consistency of repair across independently trained networks, we repeat selected experiments using three different initialization seeds. Within each seed, the reference and undersampled networks share their initial parameters, while the data partitions and undersampled subsets remain fixed across seeds.

To investigate the transferability of numerical repair strategies derived from editor interventions, we additionally train 15 severely undersampled small MLPs using new initialization seeds and considering both previously investigated and additional target classes. We follow the same training procedure and data partitioning. These networks are used exclusively for the evaluation of numerical repair methods.

Throughout the paper, we refer to the target model before any modifications by the editor as the \textit{source checkpoint}. BASE models additionally serve as controls to investigate whether editors attempt unnecessary modifications to networks without deliberately introduced deficiencies.

\subsection{Weight-Space Programming Framework}
\label{sec:wsp_framework}

\begin{figure}[t]
    \centering
    \includegraphics[width=\linewidth]{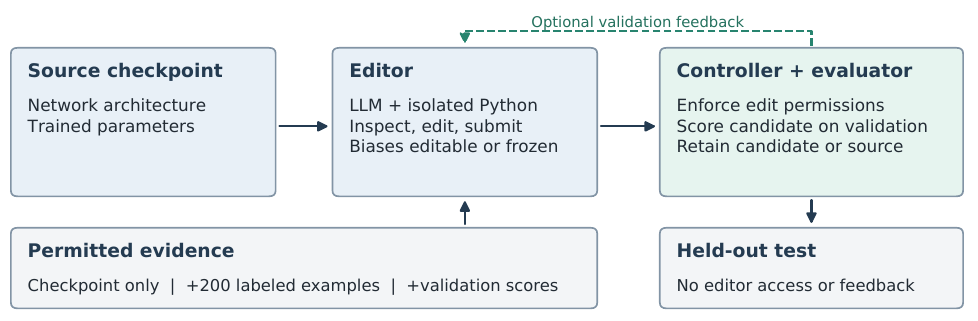}
    \caption{Overview of the weight-space programming framework. 
    The editor inspects and modifies the target model through an 
    isolated Python environment. An external controller enforces 
    the experimental restrictions, while an independent evaluator 
    assesses the proposed modifications. Depending on the experimental 
    condition, validation feedback is provided to the editor. 
    The test set is reserved for final evaluation.}
    \label{fig:overview}
\end{figure}

We establish a framework in which an editor can autonomously inspect, analyze, and modify the parameters of a target model. At the beginning of each editing session, the editor receives the architecture of the target model, its source checkpoint, and a prompt specifying the editing task and permitted operations. Figure~\ref{fig:overview} illustrates the interaction between the editor, the target model, and the external evaluation framework.

The editor interacts with the target model through a persistent Python environment with access to numerical libraries, including NumPy and PyTorch. Within this environment, it can inspect parameter tensors, perform statistical analyses, execute forward passes, and construct numerical modifications. Intermediate results and variables remain available throughout the session, allowing the editor to develop and refine its repair strategy over multiple interactions. A modified version of the target model is referred to as a \textit{candidate}. Depending on the experimental condition, the editor can obtain performance feedback on individual candidates and use this information to refine subsequent modifications.

We restrict the editor to direct parameter modifications, allowing it to derive updates through analytical calculations, including those based on available labeled examples. Conventional training procedures, such as gradient-based optimization, as well as automated parameter searches, are prohibited. The editor may, however, iteratively propose and refine individual parameter modifications based on the available evidence and performance feedback. To enforce these restrictions, we disable automatic differentiation and check the numerical code for training-related operations. All executed code, proposed modifications, and editor responses are recorded, enabling a detailed analysis of the strategies employed throughout each session.

An external controller manages the interaction between the editor and the target model, enforces the experimental restrictions, and verifies that modified checkpoints are compatible with the original architecture. Performance evaluation is conducted independently of the editor. The validation and test images remain inaccessible to the editor, as do the corresponding reference checkpoints. Each editing session is limited to 30 actions, with an execution time limit of 20 seconds per numerical action.

We investigate four LLMs with different computational requirements and reasoning capabilities: GPT-6 Astra (Astra), Gemma 4 31B (Gemma 31B), Gemma 4 12B (Gemma 12B), and Qwen3-VL 8B (Qwen). This selection allows us to investigate weight-space programming using both a proprietary frontier LLM and smaller, locally executable open-weight models.

Astra is operated with high reasoning effort, while the open-weight models use greedy decoding without extended reasoning. Gemma 12B is evaluated using 4-bit weight quantization (Q4\_0). All editors interact with the target model through text and executable code, including Qwen, which supports multimodal input but is operated in text-only mode. Further implementation details and model configurations are provided in the appendix.

\subsection{Experimental Conditions}
\label{sec:experimental_conditions}

We vary three aspects of the editing task: the information provided in the initial prompt, the availability of labeled examples and performance feedback, and the parameters that the editor is permitted to modify.

\paragraph{Prompt Disclosure.}
To investigate the ability of editors to identify deficiencies independently, we consider three levels of information disclosure in the initial prompt:

\begin{itemize}
    \item \textbf{FULL:} The editor receives information about the classification task and the specific deficiency introduced into the target model.
    \item \textbf{DATA:} The editor receives information about the classification task but is not informed about the nature or location of the deficiency.
    \item \textbf{NONE:} Neither the classification task nor the deficiency is disclosed.
\end{itemize}

In all three cases, the architecture and source checkpoint are provided. Prompt disclosure is independent of the additional information available during the editing session. Consequently, an editor operating under NONE may still infer properties of the classification task and identify deficiencies from labeled examples or performance feedback.

\paragraph{Available Evidence.}
In addition to inspecting the network parameters, an editor may benefit from observing the behavior of the target model on representative inputs. We consider three conditions that progressively restrict access to such information, as summarized in Table~\ref{tab:evidence_conditions}.

\begin{table}[t]
    \centering
    \caption{Information available to the editor during an editing session. 
    The source checkpoint and network architecture are provided in all conditions.}
    \label{tab:evidence_conditions}
    \small
    \begin{tabular}{@{}lcc@{}}
        \toprule
        \textbf{Condition} & \textbf{Labeled repair examples} & \textbf{Validation feedback} \\
        \midrule
        Repair + validation & 200 & Available \\
        Repair only & 200 & Unavailable \\
        Checkpoint only & 0 & Unavailable \\
        \bottomrule
    \end{tabular}
\end{table}

Under the Repair + validation condition, the editor receives the initial classification performance, including class-wise metrics and a confusion matrix, and can request evaluations of modified checkpoints. We limit the number of validation evaluations to ten, including the initial evaluation of the source checkpoint. This allows the editor to assess the effectiveness of its modifications and refine them based on independent performance feedback.

Under the Repair only condition, the editor can evaluate the target model and its modifications using the 200 labeled repair images. Under the Checkpoint only condition, no labeled examples or external performance feedback are provided, requiring the editor to rely on parameter inspection. In the experiments repeated across three training seeds, forward passes on self-generated inputs are also permitted.

\paragraph{Editing Permissions.}
By default, the editor is permitted to modify all trainable parameters of the target model. To investigate its ability to perform weight modifications beyond bias adjustments, we introduce an additional condition, NO BIAS, in which all bias parameters are frozen. The editor remains free to modify weights throughout the network, including both the hidden and output layers.

Our experiments combine these conditions to investigate different aspects of weight-space programming. In the initial experiments, we vary prompt disclosure across architectures and deficiencies. Subsequent experiments primarily use the DATA prompt and investigate the influence of evidence availability and editing permissions across independently trained target models.

The interaction protocol also differs between evidence conditions. When validation feedback is available, the editor must provide an initial diagnosis before inspecting the model and evaluate a modified candidate before submitting it. Without validation feedback, inspection can precede the diagnosis. In the experiments repeated across three training seeds, the editor is explicitly permitted to retain the source checkpoint if it determines that no modification is warranted.

\begin{figure}[t]
    \centering
    \includegraphics[width=\linewidth]{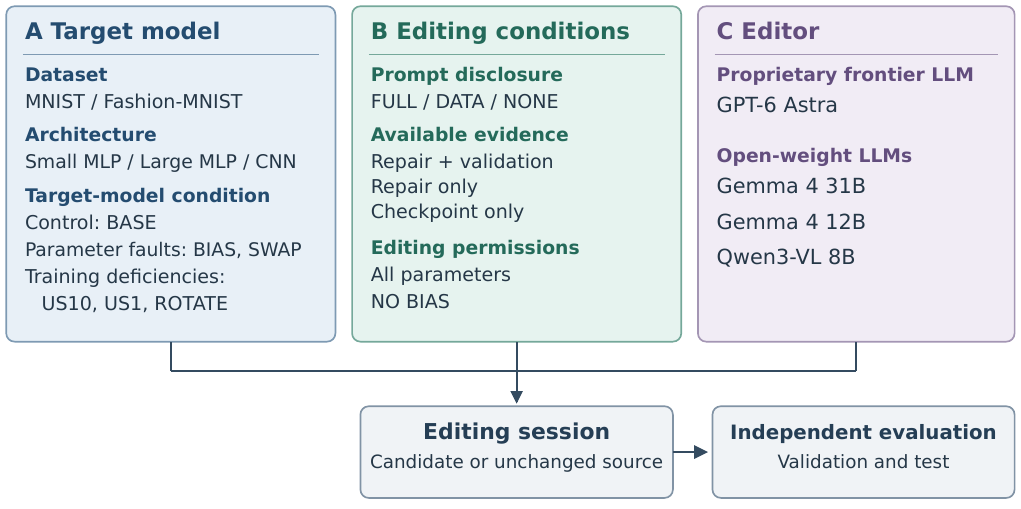}
    \caption{Overview of the experimental design. Each editing 
    session combines a target-model configuration, a set of editing 
    conditions, and an editor. The individual experiments evaluate 
    selected combinations of these dimensions.}
    \label{fig:experimental_design}
\end{figure}

Figure~\ref{fig:experimental_design} provides an overview of the 
experimental dimensions introduced throughout this section and 
their relationship within an editing session.

\subsection{Evaluation Protocol}
\label{sec:evaluation_protocol}

The objective of weight-space repair is to improve the performance of the target model while preserving its existing capabilities. We therefore evaluate each modification based on both its overall effect on classification performance and its impact on individual classes.

We use balanced accuracy as our primary evaluation metric, defined as the average recall across all classes. Given a model with parameters $\theta$ and an evaluation dataset $D$, balanced accuracy is defined as
\begin{equation}
    B(\theta;D)=\frac{1}{C}\sum_{c=1}^{C}r_c(\theta;D),
    \label{eq:balanced_accuracy}
\end{equation}
where $C$ is the number of classes and $r_c$ denotes the recall of class $c$.

To quantify the preservation of existing classification capabilities, we additionally measure the largest decrease in recall across all classes relative to the source checkpoint. We refer to this quantity as the retention loss:
\begin{equation}
    L_{\mathrm{ret}}(\theta';D)=
    \max\left(0,\max_c\left\{
    r_c(\theta_0;D)-r_c(\theta';D)
    \right\}\right),
    \label{eq:retention_loss}
\end{equation}
where $\theta_0$ denotes the parameters of the source checkpoint and $\theta'$ those of the modified model.

A submitted modification is accepted if it improves balanced accuracy on the validation set while decreasing the recall of no individual class by more than two percentage points:
\begin{equation}
    \begin{aligned}
        B(\theta';D_{\mathrm{val}})&>B(\theta_0;D_{\mathrm{val}}),\\
        L_{\mathrm{ret}}(\theta';D_{\mathrm{val}})&\leq 0.02.
    \end{aligned}
    \label{eq:acceptance_criteria}
\end{equation}

These criteria are applied independently of the information available to the editor during the editing session. Consequently, even when validation feedback is unavailable, the submitted modification is evaluated using the same acceptance criteria.

Following candidate selection, we evaluate the resulting model on the independent test set. An accepted modification that also satisfies both criteria on the test set is considered a successful held-out repair. This allows us to distinguish modifications that improve validation performance from those that generalize to previously unseen data.

If a submitted modification is rejected, the editor chooses to retain the source checkpoint, or the editing session terminates without a valid submission, the original target model is retained. When comparing repair methods, we report the change in test balanced accuracy of the retained model relative to the source checkpoint. We refer to this as the deployed test gain. Rejected submissions and unchanged models therefore contribute zero gain to this metric. Where relevant, we also report the performance of rejected candidates to analyze the effects of individual modifications.

Since the number of accepted repairs depends on the choice of acceptance criteria, we also evaluate the submitted modifications under different thresholds for balanced-accuracy gain and retention loss.

For experiments involving BASE models, retaining the original checkpoint is generally the desired outcome. We distinguish between editors explicitly deciding that no modification is necessary and sessions terminating without a valid submission.

For experiments involving multiple training seeds, we additionally report variability across independently trained networks. To quantify uncertainty arising from the finite test sets, we compute paired, class-stratified bootstrap confidence intervals for selected comparisons using 4,000 replicates. These intervals characterize performance differences on the evaluated networks.

In addition to classification performance, we analyze the parameters modified by each editor and the numerical operations used to construct the modifications. This allows us to investigate the relationship between the achieved performance improvements and the underlying repair strategies.

\FloatBarrier
\section{Weight-Space Repair Capabilities}
\label{sec:structural}
\subsection{Repair Performance and Parameter Selection}
\label{sec:repair_performance}

\begin{figure}[t]
    \centering
    \includegraphics[width=\linewidth]{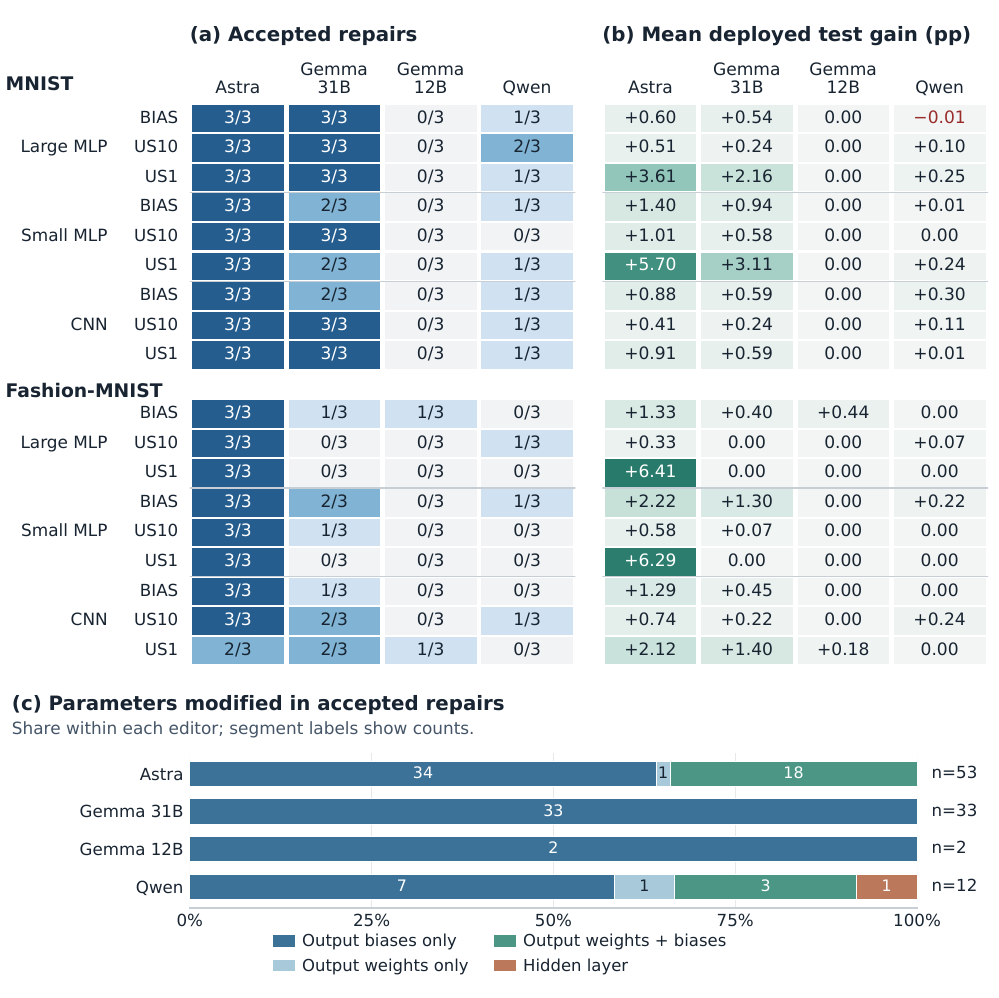}
    \caption{Repair performance and parameter selection across datasets,
    target architectures, and deficiencies. (a) Number of accepted repairs
    out of three sessions with different levels of prompt disclosure.
    (b) Mean deployed test balanced-accuracy gain across those three
    sessions, with rejected modifications contributing zero gain.
    (c) Distribution of parameter modifications among the 100
    validation-accepted repairs, grouped by editor. Segment labels denote
    the number of accepted repairs in each category.}
    \label{fig:repair_performance}
\end{figure}

We first investigate the ability of editors to repair target models affected by BIAS, US10, and US1. For each combination of dataset, architecture, and deficiency, we evaluate all four editors under the three levels of prompt disclosure. The editors receive labeled repair examples and validation feedback and are permitted to modify all parameters of the target model. This results in a total of 216 editing sessions using 18 distinct source checkpoints, with one session per editor and prompt condition for each checkpoint. Table~\ref{tab:repair_performance} summarizes the results for each editor and dataset, while Figure~\ref{fig:repair_performance} shows the individual architecture and deficiency comparisons.

\begin{table}[!htbp]
    \centering
    \caption{Repair performance across the 216-session panel.
    For each editor and dataset, the 27 sessions cover three architectures,
    three deficiencies, and three levels of prompt disclosure.
    Accepted denotes validation-accepted repairs, held-out denotes repairs
    satisfying both test criteria, and gain denotes mean deployed test
    balanced-accuracy gain in percentage points (pp) across all 27 sessions.}
    \label{tab:repair_performance}
    \small
    \begin{tabular}{@{}lcccccc@{}}
        \toprule
        & \multicolumn{3}{c}{\textbf{MNIST}}
        & \multicolumn{3}{c}{\textbf{Fashion-MNIST}} \\
        \cmidrule(lr){2-4} \cmidrule(lr){5-7}
        \textbf{Editor} & Accepted & Held-out & Gain (pp)
        & Accepted & Held-out & Gain (pp) \\
        \midrule
        Astra     & 27/27 & 26/27 & +1.67 & 26/27 & 19/27 & +2.37 \\
        Gemma 31B & 24/27 & 24/27 & +1.00 &  9/27 &  8/27 & +0.43 \\
        Gemma 12B &  0/27 &  0/27 &  0.00 &  2/27 &  2/27 & +0.07 \\
        Qwen      &  9/27 &  7/27 & +0.11 &  3/27 &  3/27 & +0.06 \\
        \bottomrule
    \end{tabular}
\end{table}

Astra achieves the most consistent repair performance across both datasets, with accepted modifications in 53 of 54 sessions, of which 45 satisfy both held-out criteria. Gemma 31B also performs well on MNIST, achieving 24 accepted repairs in 27 sessions, but exhibits considerably lower repair performance on Fashion-MNIST, with only nine accepted repairs. The smaller editors, Gemma 12B and Qwen, achieve substantially fewer accepted repairs across both datasets. We observe no consistent relationship between the number of parameters in the target model and repair performance across the three architectures. For Astra, the largest mean performance gains occur on the severely undersampled MLPs, where they range from 3.61 to 6.41 percentage points.

The accepted repairs predominantly affect the output layer (Figure~\ref{fig:repair_performance}(c)). Of the 100 modifications accepted within this experimental panel, 76 exclusively affect output biases, while another 23 modify output weights, either independently or in combination with biases. All accepted repairs by Gemma 31B and Gemma 12B in this comparison are achieved through output bias adjustments. Astra employs a wider range of interventions, modifying output weights in 19 of its 53 accepted repairs. The only modification affecting a hidden layer is performed by Qwen; we examine this case in our subsequent analysis of editor behavior.

Despite their simplicity, bias adjustments can yield substantial performance improvements. For the larger MNIST MLP under US1, Gemma 31B increases the test recall of Seven from 47.08\% to between 67.02\% and 73.93\%, compared with 96.50\% for the corresponding BASE model. However, comparing the undersampled networks with their corresponding BASE models reveals parameter differences throughout the networks. Restoring the original output bias in the larger undersampled MLPs improves recall by only 0.10 percentage points, indicating that the larger bias adjustments constructed by the editor compensate for the effects of the training-induced deficiency on the classification output.

The prevalence of bias adjustments raises the question of whether editors can also construct effective weight modifications. We investigate this using structural parameter faults and by restricting the set of editable parameters.

\subsection{Recovery of Structural Parameter Faults}
\label{sec:structural_repair}

While bias adjustments can effectively compensate for certain deficiencies, the exact reversal of the SWAP fault requires a different type of intervention. Exchanging the output weight vectors and corresponding biases of two classes changes the association between learned class representations and their predicted labels. Reversing this fault requires identifying the affected classes and restoring the original arrangement of the output parameters.

We evaluate all four editors on the small MLP using the DATA prompt, providing labeled repair examples and validation feedback without disclosing the nature of the fault. The experiments use one source checkpoint for MNIST and three independently trained source checkpoints for Fashion-MNIST. Table~\ref{tab:swap_repair} summarizes the repair performance.

\begin{table}[t]
    \centering
    \caption{Accepted repairs under the SWAP condition with 
    labeled repair examples and validation feedback. All accepted 
    repairs additionally satisfy both held-out evaluation criteria. 
    Gemma 12B uses JSON-constrained decoding on Fashion-MNIST.}
    \label{tab:swap_repair}
    \small
    \begin{tabular}{@{}lcccc@{}}
        \toprule
        \textbf{Dataset} &
        \textbf{Astra} &
        \textbf{Gemma 31B} &
        \textbf{Gemma 12B} &
        \textbf{Qwen} \\
        \midrule
        MNIST         & 1/1 & 1/1 & 0/1 & 0/1 \\
        Fashion-MNIST & 3/3 & 3/3 & 0/3 & 0/3 \\
        \bottomrule
    \end{tabular}
\end{table}

Both Astra and Gemma 31B successfully identify and reverse the exchange of output weights across all evaluated source checkpoints. On Fashion-MNIST, both editors exactly reconstruct the corresponding BASE models across all three training seeds, recovering between 17.85 and 18.14 percentage points of test balanced accuracy. These repairs involve exchanging both the output weight vectors and the corresponding biases, leaving all other parameters unchanged.

On MNIST, Astra similarly restores the original network parameters. Gemma 31B identifies the reciprocal misclassification of Seven and Nine but exchanges only the output weight vectors. The resulting model achieves performance comparable to BASE, despite retaining the exchanged biases. In contrast, neither Gemma 12B nor Qwen achieves an accepted repair on either dataset.

\begin{figure}[t]
    \centering
    \includegraphics[width=0.95\linewidth]{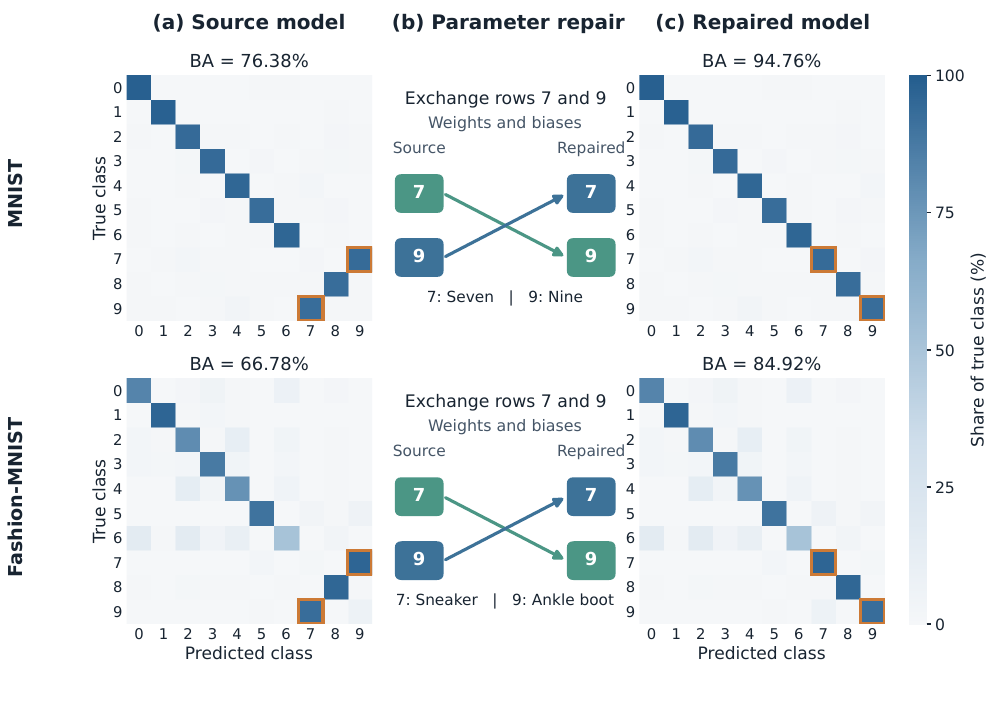}
    \caption{Recovery of exchanged output parameters by Astra on 
    MNIST and Fashion-MNIST (seeds 42 and 1001, respectively). The source and repaired 
    confusion matrices are computed on the held-out test sets and 
    normalized by true class. Exchanging the weight vectors and 
    biases of output indices 7 and 9 restores the correct class 
    associations. Orange outlines highlight the affected cells. 
    BA denotes balanced accuracy.}
    \label{fig:swap_recovery}
\end{figure}

Figure~\ref{fig:swap_recovery} illustrates two representative repairs.

These experiments demonstrate that editors can identify and reverse structural faults in the output layer, extending their capabilities beyond the compensatory bias adjustments observed in Section~\ref{sec:repair_performance}. Having established that weight modifications are possible when a specific parameter fault must be reversed, we next investigate whether editors can construct effective weight modifications for deficiencies acquired during training.

\subsection{Weight Editing Beyond Bias Adjustments}
\label{sec:weight_editing_no_bias}

The SWAP experiments demonstrate that editors can perform coordinated weight modifications to reverse specific parameter faults. We now investigate whether such modifications can also compensate for deficiencies acquired during training. To this end, we revisit class undersampling under the NO BIAS condition, preventing modifications of bias parameters while allowing weight modifications throughout the network.

We focus on US1 using the small MLP, considering the classes Seven in MNIST and Ankle boot and Pullover in Fashion-MNIST. For each dataset and target class, we evaluate all four editors on three independently trained source checkpoints using the DATA prompt and access to both labeled repair examples and validation feedback. Table~\ref{tab:no_bias_results} summarizes the results across the resulting 36 editing sessions.

\begin{table}[t]
    \centering
    \caption{Repair performance under US1 with all biases frozen. 
    Entries denote the number of accepted repairs and the mean 
    deployed test gain in percentage points across three training 
    seeds. Gemma 12B uses JSON-constrained decoding on Fashion-MNIST.}
    \label{tab:no_bias_results}
    \small
    \begin{tabular}{@{}lcccc@{}}
        \toprule
        \textbf{Dataset / Target} & 
        \textbf{Astra} & 
        \textbf{Gemma 31B} & 
        \textbf{Gemma 12B} & 
        \textbf{Qwen} \\
        \midrule
        MNIST / Seven 
            & \textbf{3/3 (+4.22)} & 1/3 (+0.44) 
            & 0/3 (0.00) & 0/3 (0.00) \\
        Fashion-MNIST / Ankle boot 
            & \textbf{3/3 (+5.22)} & 0/3 (0.00) 
            & 0/3 (0.00) & 0/3 (0.00) \\
        Fashion-MNIST / Pullover 
            & \textbf{3/3 (+1.35)} & 0/3 (0.00) 
            & 0/3 (0.00) & 0/3 (0.00) \\
        \bottomrule
    \end{tabular}
\end{table}

Astra achieves accepted repairs across all nine source checkpoints, eight of which also satisfy both held-out evaluation criteria. For MNIST, the test recall of Seven increases from 11.0--29.6\% to 61.8--66.2\%. Similarly, the recall of Ankle boot increases from 12.5--18.5\% to 65.1--73.7\%. The improvements for Pullover are considerably smaller: starting from zero recall across all three source checkpoints, Astra achieves recalls of 26.7\%, 0.8\%, and 18.1\%, respectively. The effectiveness of weight modifications thus varies substantially between target classes, even under the same degree of undersampling.

The open-weight editors exhibit greater difficulty under this restriction. Gemma 31B achieves one accepted repair on MNIST, while Gemma 12B and Qwen produce no accepted repairs in this comparison. However, additional experiments using the FULL prompt demonstrate that both smaller editors can perform direct weight modifications: Qwen achieves a successful held-out repair on MNIST, while Gemma 12B produces an accepted repair on Fashion-MNIST that exceeds the recall-loss threshold on the test set.

Analysis of the modified parameters reveals that all accepted repairs in the nine-checkpoint comparison exclusively affect the output weight matrix. In particular, Astra restricts its modifications to the output weight vector associated with the undersampled class, changing between 12 and 32 parameters per source checkpoint. The strategies employed range from scaling existing weights to constructing new update directions based on the activations of the hidden layer and their relationship to class predictions.

For the less severe US10 condition, we additionally evaluate Astra and Gemma 31B on three Fashion-MNIST checkpoints with frozen biases and Ankle boot as the undersampled class. Here, the source models already achieve test recalls of 77.4--78.8\%. Both editors decide to retain the source checkpoint across all three training seeds.

These results demonstrate that editors can develop alternative repair strategies when bias adjustments are prohibited. The consistent selection of output weights further suggests that existing features can be exploited to partially compensate for severe class undersampling. The resulting differences in repair performance motivate a closer investigation of the factors influencing the editors' ability to identify and implement effective parameter modifications.

\FloatBarrier
\section{Factors Influencing Repair Performance}
\label{sec:repair_factors}

\subsection{Influence of Prompt Disclosure}
\label{sec:prompt_disclosure}

Providing an editor with prior knowledge about the target model and its deficiency may facilitate the identification of suitable repair strategies. We investigate the influence of this information by comparing repair performance across the three levels of prompt disclosure introduced in Section~\ref{sec:experimental_conditions}. We use the experimental panel presented in Section~4.1, maintaining identical source checkpoints, access to labeled examples, validation feedback, and editing permissions across the three prompt conditions.

\begin{table}[t]
    \centering
    \caption{Number of accepted repairs across the three levels of 
    prompt disclosure. Each condition comprises nine editing sessions 
    covering three target architectures and three deficiencies.}
    \label{tab:prompt_disclosure}
    \small
    \begin{tabular}{@{}lcccccc@{}}
        \toprule
        & \multicolumn{3}{c}{\textbf{MNIST}}
        & \multicolumn{3}{c}{\textbf{Fashion-MNIST}} \\
        \cmidrule(lr){2-4}
        \cmidrule(lr){5-7}
        \textbf{Editor} 
        & \textbf{FULL} & \textbf{DATA} & \textbf{NONE}
        & \textbf{FULL} & \textbf{DATA} & \textbf{NONE} \\
        \midrule
        Astra      
            & 9/9 & 9/9 & 9/9 & 9/9 & 9/9 & 8/9 \\
        Gemma 31B  
            & 9/9 & 7/9 & 8/9 & 6/9 & 1/9 & 2/9 \\
        Gemma 12B  
            & 0/9 & 0/9 & 0/9 & 1/9 & 0/9 & 1/9 \\
        Qwen       
            & 5/9 & 1/9 & 3/9 & 3/9 & 0/9 & 0/9 \\
        \bottomrule
    \end{tabular}
\end{table}

Astra exhibits consistent repair performance regardless of prompt disclosure, achieving accepted repairs in all 18 sessions under FULL and DATA and in 17 of 18 sessions under NONE. The mean deployed test gains across both datasets are also comparable, ranging from 1.91 to 2.09 percentage points. This indicates that the available behavioral information is sufficient for Astra to construct effective modifications in most of these experiments, even without explicit knowledge of the classification task or the introduced deficiency.

Gemma 31B benefits more substantially from information about the underlying deficiency. This is particularly evident on Fashion-MNIST, where the editor achieves six accepted repairs under FULL, compared with one under DATA and two under NONE. For BIAS, disclosing the nature of the fault enables successful repairs across all three architectures, whereas providing only the classification task results in no accepted repairs. Qwen exhibits a similar pattern, achieving eight accepted repairs across both datasets under FULL, compared with one under DATA and three under NONE.

The ability to repair a network without explicit fault disclosure must also be considered in relation to the behavioral information available during editing. In all three prompt conditions, the editor receives labeled repair examples and class-wise validation metrics, which provide information about the deficiencies of the target model. We therefore investigate the role of these information sources separately by progressively restricting their availability.

\subsection{Influence of Available Evidence}
\label{sec:available_evidence}

The experiments presented so far demonstrate that editors can construct effective parameter modifications using labeled examples and validation feedback. We now investigate to what extent successful weight-space programming depends on these sources of information. By first removing validation feedback and subsequently removing access to the repair set, we assess the ability of editors to derive effective parameter modifications from progressively less information.

We compare the three evidence conditions using the small MNIST MLP under BIAS, SWAP, and US1, additionally considering US1 with all biases frozen. All experiments use the DATA prompt, leaving the identification of the deficiency to the editor. Table~\ref{tab:evidence_comparison} summarizes the results.

\begin{table}[t]
    \centering
    \caption{Number of accepted repairs across the three evidence 
    conditions on MNIST. Each condition covers four repair tasks 
    using the same source checkpoints and editing permissions.}
    \label{tab:evidence_comparison}
    \small
    \begin{tabular}{@{}lccc@{}}
        \toprule
        \textbf{Editor} &
        \textbf{Repair + validation} &
        \textbf{Repair only} &
        \textbf{Checkpoint only} \\
        \midrule
        Astra     & 4/4 & 4/4 & 0/4 \\
        Gemma 31B & 2/4 & 1/4 & 1/4 \\
        Gemma 12B & 0/4 & 0/4 & 0/4 \\
        Qwen      & 1/4 & 0/4 & 0/4 \\
        \bottomrule
    \end{tabular}
\end{table}

\paragraph{Repair Using Labeled Examples.}
Astra achieves accepted repairs across all four tasks when provided with labeled examples alone, with all four modifications also satisfying the held-out evaluation criteria. Under US1, Astra increases the test recall of Seven from 16.44\% to 58.95\% with biases editable and to 56.23\% with biases frozen. Gemma 31B achieves an even larger increase to 78.89\% when bias modifications are permitted, although the resulting modification narrowly exceeds the validation retention threshold, with a recall loss of 2.53 percentage points.

For SWAP, both Astra and Gemma 31B exactly restore the original output weights and biases on MNIST using only the repair set. Gemma 31B thus achieves exact restoration in this session, unlike the weight-only repair described in Section~\ref{sec:structural_repair}. Both editors also exactly recover all three Fashion-MNIST SWAP checkpoints under the same evidence condition. Neither Gemma 12B nor Qwen achieves an accepted SWAP repair when evaluated on a single Fashion-MNIST checkpoint. These results demonstrate that editors can identify deficiencies and construct effective parameter modifications without external performance feedback.

To investigate the reliability of repair-only editing across independently trained networks, we compare both conditions providing labeled examples for the nine US1 checkpoints introduced in Section~\ref{sec:weight_editing_no_bias}.

\begin{table}[t]
    \centering
    \caption{Number of accepted repairs under US1 with all biases 
    frozen. Entries compare Repair + validation with Repair only 
    across three training seeds per dataset and target class.}
    \label{tab:repair_only_comparison}
    \small
    \begin{tabular}{@{}lcccc@{}}
        \toprule
        \textbf{Dataset / Target} &
        \textbf{Astra} &
        \textbf{Gemma 31B} &
        \textbf{Gemma 12B} &
        \textbf{Qwen} \\
        \midrule
        MNIST / Seven
            & $3 \rightarrow 1$ & $1 \rightarrow 0$
            & $0 \rightarrow 0$ & $0 \rightarrow 0$ \\
        Fashion-MNIST / Ankle boot
            & $3 \rightarrow 1$ & $0 \rightarrow 1$
            & $0 \rightarrow 0$ & $0 \rightarrow 0$ \\
        Fashion-MNIST / Pullover
            & $3 \rightarrow 0$ & $0 \rightarrow 0$
            & $0 \rightarrow 0$ & $0 \rightarrow 0$ \\
        \midrule
        \textbf{Total}
            & $\mathbf{9 \rightarrow 2}$ 
            & $\mathbf{1 \rightarrow 1}$
            & $\mathbf{0 \rightarrow 0}$ 
            & $\mathbf{0 \rightarrow 0}$ \\
        \bottomrule
    \end{tabular}
\end{table}

For these more restrictive repair tasks, Astra achieves accepted repairs on all nine checkpoints with validation feedback, compared with two under the Repair only condition (Table~\ref{tab:repair_only_comparison}). Without validation feedback, Astra retains the source checkpoint in six of nine sessions and submits one rejected modification. Gemma 31B also constructs modifications that improve recognition of the undersampled class while adversely affecting other classes.

With only 20 repair images per class, individual classification errors correspond to changes of five percentage points in measured class recall. Assessing whether a modification preserves existing classification performance is therefore particularly challenging using the repair set alone. Validation feedback provides additional information for identifying undesirable effects and refining the magnitude of parameter modifications.

\paragraph{Checkpoint-Only Repair.}
Removing access to the repair set leaves the editor without observations of the target model's behavior on real input examples. Under these conditions, none of the editors successfully repairs the undersampled MNIST networks. Similarly, no editor successfully reverses the SWAP fault on either dataset. On Fashion-MNIST, Astra and Gemma 31B retain the source checkpoint across all three SWAP checkpoints, while neither smaller editor achieves an accepted repair on the single checkpoint evaluated.

Exchanging output weight vectors and biases preserves the individual parameter values and their aggregate statistics, making the fault difficult to identify through parameter inspection alone. Labeled examples, in contrast, expose the incorrect class associations through the resulting confusion matrix.

The BIAS condition provides a notable exception. On the MNIST checkpoint considered in Table~\ref{tab:evidence_comparison}, only Gemma 31B achieves an accepted repair through parameter inspection alone. On three additional independently trained MNIST checkpoints, Astra achieves accepted repairs by identifying the affected output bias as a statistical outlier and replacing it with the median of the remaining biases.

On Fashion-MNIST, Astra identifies the affected parameter and applies the same correction. The resulting modifications increase Ankle boot recall from 67.1--74.0\% to 95.1--96.6\%, but all three exceed the permitted recall loss on other classes. Providing labeled repair examples without validation feedback results in identical parameter modifications.

Checkpoint-only repair therefore appears particularly suitable for faults that manifest as identifiable numerical anomalies. For more complex deficiencies, behavioral information provides an important basis for connecting network parameters to their functional contributions. While labeled examples alone can enable effective repairs, validation feedback further supports the assessment and refinement of proposed modifications.

\subsection{Recognizing When Repair Is Necessary}
\label{sec:repair_necessity}

The ability to identify when a parameter modification is warranted is an important aspect of autonomous weight-space programming. In addition to repairing networks with deficiencies, an editor should be capable of assessing a target model and retaining its original parameters when no apparent deficiency is identified.

We investigate this capability using the BASE checkpoints of the small MLP across three training seeds on both datasets. The editors receive labeled repair examples without validation feedback and are permitted to retain the source checkpoint. The same task instructions are used for healthy and deficient networks, requiring the editor to independently assess whether a modification is necessary.

Astra, Gemma 31B, and Gemma 12B explicitly decide to retain the source checkpoint across all six evaluated models per editor. For Qwen, all six sessions terminate without a valid submission, and the controller retains the original checkpoints.

\subsection{Diagnosis of Model Deficiencies}
\label{sec:diagnosis}

Identifying an underperforming class does not necessarily reveal the cause of its poor recognition. For instance, low class recall may result from a corrupted output bias or insufficient training examples. We therefore distinguish between \textit{behavioral diagnosis}, referring to the identification of the affected classes, and \textit{fault diagnosis}, referring to the identification of the underlying deficiency. For BIAS and SWAP, we additionally investigate whether editors correctly localize the corrupted parameters.

We analyze the recorded diagnoses across the 501 editing sessions involving deficient models under the DATA and NONE prompt conditions. For each session, we consider the latest recorded diagnosis, which may incorporate information obtained through parameter inspection and performance feedback. We classify the diagnoses using text-based rules supplemented by an inspection of the session traces. Details of the classification procedure are provided in the appendix.

The editors correctly identify the affected classes in 222 sessions, of which 75 result in an accepted repair. An explicit identification of the underlying fault is observed in only 46 sessions, all involving BIAS or SWAP. For these two conditions, the corrupted parameters are correctly localized in 34 of 158 sessions. In most sessions, however, the recorded diagnoses provide insufficient information to determine whether the editors have identified the underlying cause.

Of the 100 accepted repairs under these prompt conditions, 69 are achieved without a fully correct explicit fault diagnosis. This includes all 61 accepted repairs on undersampled networks, indicating that editors can compensate for the effects of incomplete training data without explicitly identifying it as the cause. Conversely, 15 of the 46 sessions with a correct fault diagnosis do not result in an accepted repair. Identifying a deficiency and constructing an effective intervention thus constitute distinct aspects of weight-space programming.

\section{Understanding Successful Weight Modifications}
\label{sec:understanding_weight_modifications}

\subsection{Analysis of Editor Interventions}
\label{sec:editor_interventions}

The US1 experiments with frozen biases reveal substantial differences in repair performance between editors. To better understand how effective weight modifications are constructed, we analyze the numerical operations performed by Astra across the nine source checkpoints introduced in Section~\ref{sec:weight_editing_no_bias}.

In all nine cases, Astra restricts its modifications to the output weight vector associated with the undersampled class, despite being permitted to modify weights throughout the network. The individual repair strategies, however, differ considerably in their mathematical formulation.

For a hidden activation vector $h$, the output logit of class $c$ is given by
\begin{equation}
    z_c = w_c^\top h + b_c,
    \label{eq:output_logit}
\end{equation}
where $w_c$ and $b_c$ denote the corresponding output weights and bias, respectively. A modification $\Delta w_c$ therefore changes the class logit by
\begin{equation}
    \Delta z_c = \Delta w_c^\top h.
    \label{eq:logit_modification}
\end{equation}

Unlike a bias adjustment, the resulting change depends on the hidden activations of the individual input. This allows the editor to construct modifications that selectively increase the output score of the underrepresented class based on its learned features.

Table~\ref{tab:astra_interventions} summarizes the interventions constructed by Astra for the six Fashion-MNIST US1 checkpoints.

\begin{table}[t]
    \centering
    \caption{Weight modifications constructed by Astra for the 
    Fashion-MNIST US1 checkpoints with frozen biases. All 
    interventions exclusively modify the output weight vector 
    of the undersampled class. Evaluation counts exclude the 
    initial evaluation of the source checkpoint.}
    \label{tab:astra_interventions}
    \small
    \begin{tabular}{@{}llp{0.51\linewidth}c@{}}
        \toprule
        \textbf{Target class} & 
        \textbf{Seed} & 
        \textbf{Weight modification} & 
        \textbf{Evals.} \\
        \midrule
        Ankle boot & 1001 & Regularized update direction, reduced 
            to 75\% of the proposed magnitude & 3 \\
        & 2002 & Selective amplification of positive weights & 2 \\
        & 3003 & Doubling of the output weight vector & 1 \\
        \midrule
        Pullover & 1001 & Update direction penalizing responses 
            to non-target inputs & 2 \\
        & 2002 & Class-centroid-based correction against 
            a competing class & 3 \\
        & 3003 & Regularized update based on the median 
            classification margin deficit & 5 \\
        \bottomrule
    \end{tabular}
\end{table}

The simplest intervention consists of scaling the existing output weight vector. For Ankle boot with seed 3003, doubling its weights is sufficient to obtain an accepted repair. For seed 2002, Astra instead amplifies only positive weights associated with active hidden units. The magnitude of this modification is determined from the classification margins of correctly classified non-target repair examples, limiting the interference with other classes.

Other interventions explicitly exploit the distribution of hidden activations. For Pullover with seed 1001, Astra constructs an update direction of the form
\begin{equation}
    d = \left(Q_{\neg c} + \lambda I\right)^{-1}\mu_c,
    \label{eq:astra_regularized_direction}
\end{equation}
where $\mu_c$ denotes the mean hidden activation vector of the target class, $Q_{\neg c}$ is the second-moment matrix of the hidden activations of all remaining classes, and $\lambda$ is a regularization parameter. This formulation favors an increased response to the target class while penalizing changes associated with non-target activations.

Across five of the six Fashion-MNIST checkpoints, Astra refines its repair strategy after an initial modification fails the acceptance criteria. These refinements involve changing the update direction, reducing its magnitude, or both. Detailed mathematical formulations of the individual interventions are provided in the appendix.

Despite their different formulations, the successful interventions share three underlying principles: selecting a relevant subset of parameters, constructing an update that exploits existing hidden representations, and controlling the magnitude of the modification to preserve classification performance on other classes. These observations motivate the development of reusable numerical repair methods incorporating these principles.

\subsection{Deriving Reusable Repair Methods}
\label{sec:reusable_repair_methods}

The interventions observed in the preceding experiments suggest that successful weight-space repairs can be achieved through a range of numerical operations. Once an effective repair strategy has been identified, it may be possible to formulate a deterministic procedure that can be applied to other target models without requiring an editor to independently derive the corresponding intervention.

\paragraph{Parameter Faults.}
For SWAP, the repair strategy employed by the editors can be formulated as an assignment problem. We construct a confusion matrix from the predictions on the labeled repair examples and determine the permutation of output indices that maximizes the number of correct predictions. The corresponding output weight vectors and biases are then rearranged according to this permutation. Using the repair set alone, this procedure exactly reconstructs all three Fashion-MNIST BASE checkpoints, matching the repairs performed by Astra and Gemma 31B.

For BIAS, we implement a statistical outlier detection procedure that identifies anomalous output biases based on their deviation from the median. A detected outlier is replaced with the median of the remaining output biases, corresponding to the strategy independently employed by Astra. The procedure reproduces Astra's checkpoint-only results, achieving accepted repairs across all three MNIST checkpoints while exceeding the permitted recall loss on Fashion-MNIST. The identification of an appropriate parameter and the determination of its new value thus remain distinct aspects of the repair problem.

\paragraph{Training-Induced Deficiencies.}
In contrast to directly introduced parameter faults, class undersampling does not provide a predefined parameter modification that can be reversed. Motivated by an analytical correction constructed by Astra in our MNIST experiments, we formulate a repair procedure that adapts the output weight matrix using the hidden activations and classification scores of the repair examples.

Let $H \in \mathbb{R}^{N \times d}$ denote the matrix of hidden activations for the $N$ repair examples, where $d$ is the dimensionality of the hidden representation. Given the output weight matrix $W \in \mathbb{R}^{C \times d}$ and bias vector $b \in \mathbb{R}^{C}$, the corresponding logits are
\begin{equation}
    Z = HW^\top + \mathbf{1}b^\top.
    \label{eq:analytical_logits}
\end{equation}

For each repair example $i$, with true class $y_i$, we define its classification margin as
\begin{equation}
    m_i = Z_{i,y_i} - \max_{j \neq y_i} Z_{i,j}.
    \label{eq:classification_margin}
\end{equation}

We construct a residual matrix \(R\in\mathbb{R}^{N\times C}\) specifying the desired change in the logits:

\begin{equation}
    R_{ic}=\mathbf{1}[y_i=c]\max(0,\gamma-m_i),
    \label{eq:logit_residual}
\end{equation}

where \(\gamma=3\) defines the desired classification margin and \(\mathbf{1}[\cdot]\) denotes the indicator function. The residual matrix specifies positive corrections for true-class logits with insufficient margins and zero corrections for all other logits.

We derive two analytical update directions using the pseudoinverse and ridge regression, respectively:

\begin{equation}
    \Delta W_{\mathrm{pinv}}=(H^+R)^\top,
    \label{eq:analytical_pinv}
\end{equation}

\begin{equation}
    \Delta W_{\mathrm{ridge}}=
    \left((H^\top H+\rho I)^{-1}H^\top R\right)^\top,
    \label{eq:analytical_ridge}
\end{equation}

where $H^+$ denotes the Moore–Penrose pseudoinverse of $H$ and

\begin{equation}
    \rho=\frac{\operatorname{tr}(H^\top H)}{d}.
    \label{eq:ridge_regularization}
\end{equation}

Both formulations approximate the desired logit corrections while preserving the hidden representations and bias parameters. The ridge formulation additionally regularizes the magnitude of the weight update.

When validation feedback is available, we evaluate both candidate modifications and select the candidate with the highest validation balanced accuracy that satisfies the acceptance criteria. Under the Repair only condition, we evaluate the pseudoinverse solution on the repair set, requiring an improvement in classification accuracy without introducing errors on previously correctly classified repair examples. If no candidate satisfies the corresponding criteria, we retain the source checkpoint.

We evaluate the resulting analytical repair procedure on the nine US1 checkpoints with frozen biases introduced in Section~\ref{sec:weight_editing_no_bias}. Table~\ref{tab:reusable_repair} summarizes the results.

\begin{table}[t]
    \centering
    \caption{Accepted repairs using the analytical repair procedure
    derived from an Astra intervention and the corresponding editor
    results. Guided Gemma refers to Gemma 31B receiving a description
    of the analytical repair strategy. All experiments use US1 with
    frozen biases and three training seeds per dataset and target
    class. Dashes indicate unevaluated conditions.}
    \label{tab:reusable_repair}
    \small
    \setlength{\tabcolsep}{4pt}
    \begin{tabular}{@{}lcccccc@{}}
        \toprule
        & \multicolumn{2}{c}{\textbf{Repair + validation}}
        & \multicolumn{4}{c}{\textbf{Repair only}} \\
        \cmidrule(lr){2-3}
        \cmidrule(lr){4-7}
        \textbf{Dataset / Target}
        & \textbf{Analyt.}
        & \textbf{Astra}
        & \textbf{Analyt.}
        & \textbf{Astra}
        & \textbf{Gemma}
        & \textbf{Guided} \\
        \midrule
        MNIST / Seven
            & 3/3 & 3/3 & 3/3 & 1/3 & 0/3 & 1/3 \\
        Fashion-MNIST / Ankle boot
            & 0/3 & 3/3 & 0/3 & 1/3 & 1/3 & 0/3 \\
        Fashion-MNIST / Pullover
            & 0/3 & 3/3 & 0/3 & 0/3 & 0/3 & -- \\
        \bottomrule
    \end{tabular}
\end{table}

The analytical procedure successfully repairs all three MNIST checkpoints, including when validation feedback is unavailable. All accepted repairs additionally satisfy the held-out evaluation criteria. This demonstrates that a strategy derived by an editor can be translated into a reusable procedure and applied successfully to independently trained networks.

However, applying the same procedure to Fashion-MNIST yields substantially different results. Although the pseudoinverse solutions improve validation balanced accuracy and target-class recall across all six checkpoints, they introduce recall losses of between 2.51 and 5.85 percentage points on other classes. Regularization alone is insufficient to produce accepted repairs. Astra, in contrast, successfully adapts its interventions to all six checkpoints when validation feedback is available.

\paragraph{Transfer of Repair Strategies Through Guidance.}
An alternative to implementing the discovered strategy as a deterministic procedure is to provide another editor with guidance on how to construct the parameter modification. We investigate this approach using Gemma 31B under the Repair only condition. We extend the prompt with a description of the analytical strategy, instructing the editor to derive an output weight correction from the hidden activations and classification margins of the labeled repair examples.

On MNIST, this guidance improves the number of accepted repairs from zero to one across three training seeds. On Fashion-MNIST, however, none of the three guided modifications is accepted. Analyzing the numerical operations reveals that Gemma constructs separate least-squares problems using only the examples belonging to each respective class. Consequently, the effects of the modifications on examples from other classes are not accounted for when deriving the weight updates. The resulting modifications reduce classification accuracy on the repair set from 80--82\% to 41.5--58.5\%.

These results illustrate that the transfer of repair strategies between editors depends on both the mathematical interpretation of the provided guidance and the subsequent implementation of the strategy. While guidance can facilitate the construction of effective interventions, translating a discovered strategy into a reusable numerical procedure provides greater control over its implementation.

A fundamental difference between the analytical procedure and the interventions analyzed in Section~\ref{sec:editor_interventions} lies in the selection of editable parameters and the magnitude of the resulting modifications. While the analytical procedure treats all output weight vectors symmetrically and applies the computed update directly, Astra selectively modifies the weights of the undersampled class and adjusts the magnitude of its interventions. We therefore investigate the individual contributions of these two mechanisms to repair performance.

\subsection{Explaining the Effectiveness of Weight Modifications}
\label{sec:repair_effectiveness}

The differences between Astra's interventions and the analytical procedure motivate a closer investigation of parameter selection, update magnitude, and the mathematical formulation of the correction. We first evaluate their individual contributions using the same nine US1 checkpoints.

\paragraph{Parameter Selection and Update Magnitude.}
We extend the analytical procedure by restricting the modification to the output weight vector of the class with the lowest recall on the repair set. This identifies the undersampled class across all nine checkpoints. The analytical correction is still computed using all repair examples, preserving the original update direction for the selected weight vector. To investigate the influence of the update magnitude, we additionally introduce a scaling factor:
\begin{equation}
    W'=W+\alpha\Delta W,\qquad
    \alpha\in\{0.25,0.50,0.75,1.00\}.
    \label{eq:damping}
\end{equation}
We refer to this approach as damping. For both analytical update directions, we evaluate the four scaling factors and select the modification with the highest validation balanced accuracy that satisfies the acceptance criteria. Including the source checkpoint, this requires nine validation evaluations.

As shown in Table~\ref{tab:numerical_repair_comparison}, restricting the modification to a single output weight vector increases the number of accepted repairs from three to eight. Combining parameter selection with damping yields accepted repairs across all nine checkpoints, with every modification also satisfying the held-out evaluation criteria. The resulting mean deployed test gain of 3.52 percentage points closely matches Astra's gain of 3.59 percentage points.

\paragraph{Comparison with Conventional Repair Methods.}
To assess whether the analytical formulation itself contributes to the effectiveness of the repair, we compare it with conventional fine-tuning using Adam. We optimize either the entire output weight matrix or the weight vector of the identified class using cross-entropy loss on the repair set. Hidden-layer parameters and biases remain frozen. Candidate selection is restricted to nine predefined training epochs and the source checkpoint, maintaining a common validation evaluation budget.

We additionally formulate a constrained quadratic optimization problem that encourages an increase in the classification margins of target-class examples while preserving previously correct predictions of non-target repair examples. The resulting single-row correction is evaluated both directly and with damping. Detailed formulations and optimization settings are provided in the appendix.

\begin{table}[!htbp]
    \centering
    \small
    \caption{Comparison of autonomous weight editing and numerical repair methods across nine US1 checkpoints with frozen biases.
    All methods use the same repair set and a maximum of ten validation evaluations.
    Test gain denotes the mean deployed test balanced-accuracy gain in percentage points.}
    \label{tab:numerical_repair_comparison}
    \begin{tabularx}{\linewidth}{@{}Xcccc@{}}
        \toprule
        \textbf{Method}
        & \textbf{Accepted}
        & \shortstack{\textbf{Held-out}\\\textbf{success}}
        & \shortstack{\textbf{Test gain}\\\textbf{(pp)}}
        & \shortstack{\textbf{Val.}\\\textbf{evaluations}} \\
        \midrule
        \multicolumn{5}{@{}l}{\textit{Autonomous weight editing}} \\
        Astra                   & 9/9 & 8/9 & +3.59 & 2--6 \\
        Gemma 31B               & 1/9 & 1/9 & +0.15 & 2--5 \\
        \addlinespace
        \multicolumn{5}{@{}l}{\textit{Analytical repair}} \\
        All rows                & 3/9 & 3/9 & +1.34 & 3 \\
        Single row              & 8/9 & 8/9 & +3.22 & 3 \\
        All rows + damping      & 8/9 & 5/9 & +2.10 & 9 \\
        Single row + damping    & 9/9 & 9/9 & +3.52 & 9 \\
        \addlinespace
        \multicolumn{5}{@{}l}{\textit{Conventional fine-tuning}} \\
        All output weights      & 5/9 & 2/9 & +0.45 & 10 \\
        Single row              & 9/9 & 8/9 & +3.60 & 10 \\
        \addlinespace
        \multicolumn{5}{@{}l}{\textit{Constrained repair}} \\
        Single row              & 0/9 & 0/9 & 0.00  & 2 \\
        Single row + damping    & 9/9 & 9/9 & +3.35 & 5 \\
        \bottomrule
    \end{tabularx}
\end{table}

Restricting conventional fine-tuning to a single output weight vector substantially improves repair performance, achieving results comparable to both Astra and the extended analytical procedure. The difference in mean test gain between Astra and single-row fine-tuning is $-0.006$ percentage points, with a paired bootstrap 95\% confidence interval of $[-0.076, 0.067]$ across the shared test examples. The constrained repair experiments further emphasize the importance of controlling the update magnitude. Although all full-strength solutions preserve previously correct non-target predictions on the repair set, none satisfies the validation acceptance criteria. Reducing the magnitude of these modifications to 50\% yields successful held-out repairs across all nine checkpoints.

Across the different numerical approaches, parameter selection and update magnitude emerge as central factors determining repair performance. Astra independently incorporates these principles into its interventions, while conventional methods achieve comparable results when designed accordingly.

Under the Repair only condition, the extended analytical procedure also achieves successful repairs. When selecting candidates based on improvements on the repair set while preserving all previously correct predictions, the damped all-row procedure produces six successful held-out repairs, while its single-row counterpart produces five. Astra achieves two accepted repairs under the same evidence condition. For the less severe US10 deficiency, however, none of the six numerical methods evaluated on the three Fashion-MNIST checkpoints achieves an accepted repair, consistent with the abstentions observed in Section~\ref{sec:weight_editing_no_bias}.

\paragraph{Repair with Editable Biases.}
The numerical comparisons so far focus on the NO BIAS condition, although most accepted repairs in our initial experiments consist of bias adjustments. We therefore extend the comparison to simpler numerical interventions on the twelve undersampled checkpoints introduced in Section~\ref{sec:repair_performance}. We consider three approaches: adding a scalar correction to the output bias of the class with the lowest repair-set recall, scaling its output weight vector, and adjusting its weight-vector norm toward the median norm of the remaining classes. We additionally evaluate fine-tuning of the output biases and the complete output layer. All methods use the same repair set and a maximum of ten validation evaluations.

\begin{table}[!htbp]
    \centering
    \small
    \caption{Comparison of autonomous weight editing and numerical repair methods on the twelve undersampled source checkpoints introduced in Section~\ref{sec:repair_performance}.
    Each editor is evaluated under three levels of prompt disclosure per checkpoint, while each numerical method is evaluated once per checkpoint.
    All methods receive labeled repair examples and access to validation feedback.
    Test gain denotes the mean deployed test balanced-accuracy gain in percentage points.}
    \label{tab:editable_bias_comparison}
    \begin{tabularx}{\linewidth}{@{}Xccc@{}}
        \toprule
        \textbf{Method}
        & \textbf{Accepted}
        & \shortstack{\textbf{Held-out}\\\textbf{success}}
        & \shortstack{\textbf{Test gain}\\\textbf{(pp)}} \\
        \midrule
        \multicolumn{4}{@{}l}{\textit{Autonomous weight editing}} \\
        Astra                         & 35/36 & 28/36 & \textbf{+2.38} \\
        Gemma 31B                     & 22/36 & 21/36 & +0.72 \\
        Gemma 12B                     &  1/36 &  1/36 & +0.02 \\
        Qwen                          &  8/36 &  7/36 & +0.08 \\
        \addlinespace
        \multicolumn{4}{@{}l}{\textit{Numerical repair}} \\
        Scalar output bias adjustment &  9/12 &  7/12 & +1.70 \\
        Direct weight-vector scaling  &  8/12 &  5/12 & +1.97 \\
        Weight-norm rebalancing       &  7/12 &  7/12 & +0.28 \\
        Output bias fine-tuning       & 12/12 & 10/12 & +0.60 \\
        Output-layer fine-tuning      &  5/12 &  2/12 & +0.30 \\
        \bottomrule
    \end{tabularx}
\end{table}

Table~\ref{tab:editable_bias_comparison} summarizes the results. Direct weight scaling and scalar bias adjustment achieve the largest mean performance gains among the numerical methods, although neither matches Astra. Fine-tuning the output biases yields a larger proportion of successful held-out repairs but considerably smaller improvements.

An important factor in the effectiveness of the targeted numerical methods is the identification of the affected class. Selecting the class with the lowest repair-set recall correctly identifies the undersampled class on all six US1 checkpoints, but on only one of the six US10 checkpoints. Similarly, when applying the scalar bias adjustment to the BIAS checkpoints, the affected class is correctly identified in only one of six cases. For less pronounced deficiencies, identifying the appropriate parameters may therefore require information beyond the observed class recall.

\paragraph{Random Parameter Modifications.}
To investigate how much of the observed repair performance can be attributed to parameter selection and evaluation alone, we additionally consider random modifications of output parameters. For each source checkpoint and applicable perturbation method, we sample 30 independent update directions and evaluate nine predefined signed step sizes per direction. We distinguish between modifications targeting a randomly selected class and those targeting the class with the lowest repair-set recall.

Random modifications frequently satisfy the validation acceptance criteria, even on networks without deliberately introduced deficiencies. On the six BASE checkpoints, targeted random weight modifications are accepted in 153 of 180 trials, despite yielding a mean deployed test gain of approximately zero. On the nine US1 checkpoints with frozen biases, the same procedure achieves a mean deployed test gain of 1.33 percentage points, compared with Astra's 3.59 percentage points. These results illustrate that identifying a suitable subset of parameters can already facilitate repair, while the construction of an appropriate update direction enables substantially larger improvements.

Taken together, these experiments demonstrate that relatively simple numerical procedures can reproduce many of the benefits of autonomous weight editing once suitable parameters and interventions have been identified. The ability of an editor to select and adapt its repair strategy to the characteristics of the target model may therefore be particularly valuable when a predefined procedure is insufficient.

\subsection{Transferability of Numerical Repair Strategies}
\label{sec:repair_transferability}

The numerical repair methods investigated in the preceding sections are informed by interventions observed on specific source checkpoints. To investigate their applicability beyond these checkpoints, we evaluate the same procedures on independently trained networks without modifying their formulations or hyperparameters.

We train 15 additional small MLPs under US1, using three new initialization seeds for each target class. Alongside the previously investigated classes Seven, Ankle boot, and Pullover, we consider Three in MNIST and Shirt in Fashion-MNIST. All networks use the existing data partitions and training procedure. We retain the NO BIAS restriction and evaluate the numerical methods using labeled repair examples and validation feedback. Selecting the class with the lowest recall on the repair set correctly identifies the undersampled class across all 15 checkpoints.

\begin{table}[!htbp]
    \centering
    \small
    \caption{Transfer of numerical repair methods to 15 independently trained US1 checkpoints with frozen biases.
    All methods use labeled repair examples and validation feedback, retaining their original configurations.
    Test gain denotes the mean deployed test balanced-accuracy gain in percentage points.}
    \label{tab:repair_transferability}
    \begin{tabularx}{\linewidth}{@{}Xccc@{}}
        \toprule
        \textbf{Method}
        & \textbf{Accepted}
        & \shortstack{\textbf{Held-out}\\\textbf{success}}
        & \shortstack{\textbf{Test gain}\\\textbf{(pp)}} \\
        \midrule
        \multicolumn{4}{@{}l}{\textit{Analytical repair}} \\
        All rows                     &  7/15 &  6/15 & +1.87 \\
        Single row                   & 11/15 &  8/15 & +2.92 \\
        Single row + damping         & 13/15 & 10/15 & +3.00 \\
        \addlinespace
        \multicolumn{4}{@{}l}{\textit{Conventional fine-tuning}} \\
        Single row                   & 11/15 & 10/15 & +2.96 \\
        \addlinespace
        \multicolumn{4}{@{}l}{\textit{Constrained repair}} \\
        Single row + damping         & 14/15 & \textbf{13/15} & \textbf{+3.10} \\
        \addlinespace
        \multicolumn{4}{@{}l}{\textit{Weight scaling}} \\
        Direct weight-vector scaling & 11/15 & 10/15 & +2.81 \\
        Weight-norm rebalancing      &  7/15 &  7/15 & +0.51 \\
        \bottomrule
    \end{tabularx}
\end{table}

Table~\ref{tab:repair_transferability} summarizes the results. The benefits of restricting modifications to a single output weight vector and controlling their magnitude extend to the new networks. Constrained repair with damping achieves the highest number of successful held-out repairs and the largest mean performance gain among the evaluated methods. Direct weight scaling also achieves substantial improvements despite its comparatively simple formulation.

However, repair performance varies considerably between target classes. For constrained repair with damping, the mean test balanced-accuracy gains on Seven and Ankle boot remain comparable to those observed on the original checkpoints. Among the two newly investigated classes, Three benefits from a mean improvement of 4.48 percentage points, whereas Shirt improves by only 0.05 percentage points, despite two of the three repairs satisfying the held-out evaluation criteria. The magnitude of the recovered capabilities therefore provides important information beyond the number of successful repairs.

We also observe differences between the methods when validation feedback is unavailable. Under the Repair only condition, the damped analytical procedure restricted to a single output weight vector achieves ten successful held-out repairs, with a mean deployed test gain of 2.79 percentage points. In contrast, none of the constrained repair candidates satisfies the validation acceptance criteria when selected using the repair set alone.

These results demonstrate that numerical repair strategies derived from editor interventions can be applied successfully to new networks and target classes. Their effectiveness depends on both the nature of the deficiency and the information available for selecting an appropriate modification.

\section{Limitations of Autonomous Weight Editing}
\label{sec:limitations_weight_editing}

\subsection{Repair Beyond the Output Layer}
\label{sec:repair_beyond_output}

The repair strategies analyzed in the preceding sections primarily exploit existing hidden representations by modifying the parameters of the output layer. This pattern extends beyond accepted repairs. Of the 581 parameter modifications evaluated during sessions with validation feedback, 571 exclusively affect the output layer. Similarly, of the 88 valid parameter modifications rejected on validation, 84 affect only the output layer. The preference for output-layer modifications is therefore already apparent in the interventions proposed by the editors.

Across all 629 editing sessions, 146 of the 147 accepted repairs exclusively modify output-layer parameters. Interestingly, the only exception appears to result from a misinterpretation by Qwen. The editor mistakes the weight vector of a hidden unit for the output weight vector of the underperforming class. Although this modification improves test balanced accuracy by 0.22 percentage points, it is an unintended intervention rather than a deliberate attempt to modify the learned representation.

We do, however, observe deliberate modifications of internal representations. In one US10 experiment on the larger Fashion-MNIST MLP with all parameters editable, Astra repurposes inactive hidden units to introduce a class-specific discriminant, adjusting both their incoming weights and their connections to the output layer. Both attempted modifications improve validation balanced accuracy but narrowly exceed the permitted retention loss. Astra subsequently obtains an accepted repair through an output-layer modification.

To investigate whether the repair capabilities of editors extend to more specific visual deficiencies, we consider the ROTATE condition. Unlike class undersampling, this condition selectively impairs the recognition of particular transformations of a class. A suitable repair should therefore improve recognition of rotated instances while preserving classification performance on other inputs.

We evaluate Gemma 31B, Gemma 12B, and Qwen on the small MLP and CNN under the Repair only and Checkpoint only conditions, resulting in 24 editing sessions across both datasets. In addition to classification performance on rotated inputs, we assess the preservation of performance on the original, unrotated images.

None of the evaluated editors achieves an accepted repair. Nevertheless, individual modifications yield improvements in the recognition of rotated instances. On MNIST, Gemma 31B increases the recall of rotated instances of Seven from 45.62\% to 56.81\% for the small MLP and from 51.17\% to 59.63\% for the CNN. On Fashion-MNIST, Gemma 31B increases the CNN's recall of rotated Ankle boot instances from 39.7\% to 76.0\%. This improvement, however, is accompanied by a decrease in balanced accuracy of 37.12 percentage points on rotated inputs. We also observe attempts to improve rotation robustness through direct modifications of convolutional filters, neither of which results in an accepted repair.

Throughout our experiments, editors predominantly compensate for deficiencies by adapting the classification output to existing representations. Although individual interventions demonstrate that editors can construct deliberate modifications of internal parameters, achieving targeted behavioral improvements through such modifications remains an important direction for further investigation.

\subsection{Reliability of Autonomous Repair}
\label{sec:repair_reliability}

Effective autonomous repair requires both the construction of suitable parameter modifications and the ability to assess their consequences. The latter remains challenging even when editors receive independent performance feedback.

In one MNIST US1 experiment, Gemma 12B constructs a candidate by scaling the output weight vector of Seven by a factor of 1.1. This modification improves validation balanced accuracy by 0.80 percentage points without decreasing the recall of any class. The editor subsequently increases the scaling factor to 2.75, achieving a larger improvement of 5.88 percentage points but decreasing the recall of Nine by 2.53 percentage points. Despite having access to both evaluation results, the editor submits the latter candidate, which is rejected.

This behavior is not an isolated occurrence. In 56 sessions, editors submit modifications that violate the retention criterion despite having access to the corresponding validation results. We also observe implementation errors, with five sessions involving incorrect layer identification or modifications of protected parameters.

Across the 326 editing sessions with validation feedback, we identify 131 sessions in which an evaluated candidate satisfies the acceptance criteria. However, only 127 sessions conclude with an accepted submission. In three of the remaining four sessions, the editor submits an inadmissible candidate, while the fourth session terminates without a valid submission. Automatically retaining the best candidate satisfying the acceptance criteria would therefore recover four additional repairs at the validation stage without requiring further evaluations.

A separate challenge concerns the generalization of accepted modifications. Of the 147 validation-accepted repairs, 14 do not satisfy the held-out evaluation criteria. As observed in Section~\ref{sec:repair_performance}, only 19 of Astra's 26 accepted Fashion-MNIST repairs also satisfy the held-out evaluation criteria. Consequently, even modifications selected using independent validation feedback can introduce undesirable effects on previously unseen inputs.

The random perturbation experiments in Section~\ref{sec:repair_effectiveness} further demonstrate that the acceptance criteria can be satisfied by modifications yielding negligible performance gains. Increasing the required validation balanced-accuracy gain to one percentage point reduces the number of accepted repairs from 147 to 94, while the mean deployed test gain across all 629 sessions decreases only from 0.89 to 0.85 percentage points. Small improvements therefore have a considerably larger effect on the number of accepted repairs than on the overall performance gain.

These observations motivate a distinction between the ability to discover effective parameter modifications, the reliable selection of those modifications, and the generalization of their effects. Integrating autonomous weight editing with systematic candidate evaluation and selection represents a promising direction for improving repair reliability.

\section{Discussion and Conclusion}
\label{sec:discussion_conclusion}

Our investigation demonstrates that current LLMs can perform effective weight-space repairs across different network architectures and types of deficiencies. The editors identify and reverse parameter faults, compensate for deficiencies introduced during training, and construct numerical interventions of varying complexity. The extent of these capabilities differs considerably between editors and depends on the information available during the editing process. While certain parameter faults can be identified through statistical analysis of network parameters alone, access to labeled examples substantially expands the range of possible interventions. Validation feedback further facilitates the assessment and refinement of these modifications. Interestingly, effective repairs do not necessarily require an explicit identification of the underlying cause of a deficiency. Editors can often identify and compensate for its effects on network behavior.

A particularly promising aspect of WSP is the ability of LLMs to autonomously identify suitable repair strategies. The numerical interventions constructed by Astra illustrate how an editor can adapt its approach to the characteristics of an individual target model, selecting relevant parameters and determining appropriate modifications. While simple numerical procedures reproduce some of these interventions, their effectiveness depends considerably on the selection of parameters and the magnitude of the modification. Incorporating these principles into analytical repair and conventional fine-tuning yields performance comparable to Astra on severely undersampled MLPs with frozen biases. The resulting numerical procedures also transfer to independently trained networks, although their effectiveness varies between target classes. This suggests that the particular value of WSP lies in the flexibility with which editors can formulate repair problems and identify suitable mathematical solutions. Translating these solutions into reusable procedures could substantially reduce the computational effort required for subsequent repairs.

The ability to reason about and deliberately modify learned representations presents a more fundamental challenge. Despite providing editors with access to parameters throughout the target network, both attempted and successful modifications are predominantly confined to the output layer. The editors primarily exploit existing representations to compensate for undesirable classification behavior. Individual attempts to modify internal parameters demonstrate that editors can construct interventions beyond the classification layer. However, the extent to which they can deliberately alter specific learned capabilities remains unclear. Developing the ability to associate specific aspects of learned representations with individual network parameters and construct targeted modifications remains an important direction for WSP research.

Our study deliberately focuses on compact neural networks and established classification benchmarks to facilitate a detailed analysis of individual interventions. Extending these findings to larger architectures and more complex tasks requires further investigation. The comparisons between editors also reflect differences in their inference configurations, including reasoning effort and numerical precision. Similarly, the evidence comparisons reflect differences in the interaction protocol alongside differences in the information available to the editors. Our numerical repair methods are informed by previously observed editor interventions, and their subsequent evaluation on new checkpoints establishes transferability within the investigated datasets and architectures. Their applicability to other types of deficiencies remains to be established.

Taken together, our findings suggest two complementary directions for future research. From a practical perspective, combining autonomous strategy discovery with established numerical repair methods and systematic candidate selection could provide an effective framework for model adaptation and maintenance. From a more fundamental perspective, investigating the ability of LLMs to interpret and modify internal representations could extend WSP toward more targeted changes of learned capabilities. Progress in both directions could establish weight-space programming as a valuable tool for interacting with trained neural networks, complementing conventional approaches to model optimization.

\section*{Declarations}

\paragraph{Code and Data Availability.}
The experiments use the publicly available MNIST and Fashion-MNIST datasets. The experimental code, source checkpoints, configurations, and result records are available at \url{https://github.com/FabSchmeiss/FromDiagnosisToRepair}

\paragraph{AI Assistance.}
OpenAI's ChatGPT and Codex were used to assist with experimental implementation, numerical analysis, and manuscript drafting and revision. Anthropic's Claude was used to provide critical feedback on the manuscript. The authors take full responsibility for the scientific content and conclusions of this work.

\paragraph{Funding.}
No specific funding was received for this work.

\paragraph{Competing Interests.}
The authors declare no competing interests.

\bibliographystyle{plainnat}
\bibliography{references}

@misc{takehi2026sparks,
 author = {Takehi, Rikiya and Teoh, Jayden and Zhang, Alex and Khattab, Omar},
 title = {Sparks of Weight-Space Programming: {LLMs} Can Natively Read \& Write Neural Network Weights},
 year = {2026}, month = nov, howpublished = {Technical blog post},
 url = {https://rikiyat.github.io/blog/weight-space-programming/}
}

@misc{goworek2026replicating,
 author = {Goworek, Roksana and Hickey, Alexander and Nanni, Federico and O'Reilly, Martin},
 title = {Replicating and Extending Weight-Space Programming: Frontier {LLMs} Compile Programs into Weights and Read Input Layers},
 year = {2026}, howpublished = {arXiv preprint arXiv:2611.21449}, url={https://arxiv.org/abs/2611.21449}
}

@misc{marasini2026weightbench,
 author = {Marasini, Aayush and Khadka, Barsat and Rahimi, Nick},
 title = {{WeightBench}: Evaluating Language Models as Weight-Space Programmers},
 year = {2026}, howpublished = {arXiv preprint arXiv:2611.18553}, url={https://arxiv.org/abs/2611.18553}
}

@misc{ropinski2026training,
 author = {Ropinski, Timo and Kranz, Sebastian},
 title = {Training Vision Models for {LLM}-Driven Weight-Space Programming},
 year = {2026}, howpublished = {arXiv preprint arXiv:2611.26408}, url={https://arxiv.org/abs/2611.26408}
}

@misc{aluguvelly2026repair,
 author = {Aluguvelly, Avinash Goutham},
 title = {Weight Space Programming for Vision Language Model Repair},
 year = {2026}, howpublished = {arXiv preprint arXiv:2611.23615}, url={https://arxiv.org/abs/2611.23615}
}

@misc{li2026weightloop,
 author = {Li, Mengran and Li, Bo and Zhao, Weijing and Zhang, Chengyang and Zhang, Boyu and Xu, Jinfeng and Zang, Zelin and Leung, Victor C. M. and Li, Stan Z.},
 title = {{WeightLoop}: Weight-Space Programming with Experimental Feedback},
 year = {2026}, howpublished = {arXiv preprint arXiv:2611.07319}, url={https://arxiv.org/abs/2611.07319}
}

@misc{li2026weightcode,
 author = {Li, Bo and Cui, Taoyong and Zhang, Bob and Li, Mengran and Zhang, Chengyang and Zhang, Yang and Heng, Pheng Ann and Ouyang, Wanli and Yin, Zhenfei and Wu, Yingcheng and Yang, Ling},
 title = {{WeightCode}: Installing New Capabilities into Neural Networks via Weight-Space Programming},
 year = {2026}, howpublished = {arXiv preprint arXiv:2611.25476}, url={https://arxiv.org/abs/2611.25476}
}

@article{lecun1998gradient,
 author = {LeCun, Yann and Bottou, L\'eon and Bengio, Yoshua and Haffner, Patrick},
 title = {Gradient-Based Learning Applied to Document Recognition},
 journal = {Proceedings of the IEEE}, volume={86}, number={11}, pages={2278--2324}, year={1998}, doi={10.1109/5.726791}
}

@inproceedings{menon2021longtail,
 author = {Menon, Aditya Krishna and Jayasumana, Sadeep and Rawat, Ankit Singh and Jain, Himanshu and Veit, Andreas and Kumar, Sanjiv},
 title = {Long-Tail Learning via Logit Adjustment}, booktitle={International Conference on Learning Representations}, year={2021}
}

@misc{xiao2017fashion,
 author={Xiao, Han and Rasul, Kashif and Vollgraf, Roland},
 title={{Fashion-MNIST}: A Novel Image Dataset for Benchmarking Machine Learning Algorithms},
 year={2017}, howpublished={arXiv preprint arXiv:1708.07747}, url={https://arxiv.org/abs/1708.07747}
}

@inproceedings{kingma2015adam,
 author={Kingma, Diederik P. and Ba, Jimmy}, title={Adam: A Method for Stochastic Optimization},
 booktitle={International Conference on Learning Representations}, year={2015}, url={https://arxiv.org/abs/1412.6980}
}

@inproceedings{kang2020decoupling,
 author={Kang, Bingyi and Xie, Saining and Rohrbach, Marcus and Yan, Zhicheng and Gordo, Albert and Feng, Jiashi and Kalantidis, Yannis},
 title={Decoupling Representation and Classifier for Long-Tailed Recognition}, booktitle={International Conference on Learning Representations}, year={2020}, url={https://openreview.net/forum?id=r1gRTCVFvB}
}

@inproceedings{kirichenko2023last,
 author={Kirichenko, Polina and Izmailov, Pavel and Wilson, Andrew Gordon},
 title={Last Layer Re-Training is Sufficient for Robustness to Spurious Correlations}, booktitle={International Conference on Learning Representations}, year={2023}, url={https://arxiv.org/abs/2204.02937}
}

@inproceedings{sotoudeh2021provable,
 author={Sotoudeh, Matthew and Thakur, Aditya V.}, title={Provable Repair of Deep Neural Networks}, booktitle={ACM SIGPLAN International Conference on Programming Language Design and Implementation}, pages={588--603}, year={2021}, doi={10.1145/3453483.3454064}
}

@inproceedings{usman2021nnrepair,
 author={Usman, Muhammad and Gopinath, Divya and Sun, Youcheng and Noller, Yannic and P{\u{a}}s{\u{a}}reanu, Corina S.}, title={{NNrepair}: Constraint-Based Repair of Neural Network Classifiers}, booktitle={Computer Aided Verification}, pages={3--25}, year={2021}, doi={10.1007/978-3-030-81685-8_1}
}

@article{tao2023aprnn,
 author={Tao, Zhe and Nawas, Stephanie and Mitchell, Jacqueline and Thakur, Aditya V.}, title={Architecture-Preserving Provable Repair of Deep Neural Networks}, journal={Proceedings of the ACM on Programming Languages}, volume={7}, number={PLDI}, year={2023}, doi={10.1145/3591238}
}

@article{sohn2023arachne,
 author={Sohn, Jeongju and Kang, Sungmin and Yoo, Shin}, title={Arachne: Search-Based Repair of Deep Neural Networks}, journal={ACM Transactions on Software Engineering and Methodology}, volume={32}, number={4}, articleno={85}, year={2023}, doi={10.1145/3563210}
}

@inproceedings{hase2023localization,
 author={Hase, Peter and Bansal, Mohit and Kim, Been and Ghandeharioun, Asma}, title={Does Localization Inform Editing? Surprising Differences in Causality-Based Localization vs. Knowledge Editing in Language Models}, booktitle={Advances in Neural Information Processing Systems}, volume={36}, year={2023}
}

@inproceedings{meng2022rome,
 author={Meng, Kevin and Bau, David and Andonian, Alex and Belinkov, Yonatan}, title={Locating and Editing Factual Associations in GPT}, booktitle={Advances in Neural Information Processing Systems}, year={2022}, url={https://arxiv.org/abs/2202.05262}
}

@inproceedings{meng2023memit,
 author={Meng, Kevin and Sharma, Arnab Sen and Andonian, Alex J. and Belinkov, Yonatan and Bau, David}, title={Mass-Editing Memory in a Transformer}, booktitle={International Conference on Learning Representations}, year={2023}
}

@misc{kim2025fault,
 author={Kim, Jinhan and Humbatova, Nargiz and Jahangirova, Gunel and Yoo, Shin and Tonella, Paolo}, title={Fault Localisation and Repair for DL Systems: An Empirical Study with LLMs}, year={2025}, howpublished={arXiv preprint arXiv:2506.03396}, url={https://arxiv.org/abs/2506.03396}
}

@inproceedings{hu2022lora,
  title     = {{LoRA}: Low-Rank Adaptation of Large Language Models},
  author    = {Hu, Edward J. and Shen, Yelong and Wallis, Phillip
               and Allen-Zhu, Zeyuan and Li, Yuanzhi and Wang, Shean
               and Wang, Lu and Chen, Weizhu},
  booktitle = {International Conference on Learning Representations},
  year      = {2022},
  url       = {https://arxiv.org/abs/2106.09685}
}

@inproceedings{ainsworth2023git,
  title     = {Git Re-Basin: Merging Models Modulo Permutation Symmetries},
  author    = {Ainsworth, Samuel K. and Hayase, Jonathan
               and Srinivasa, Siddhartha},
  booktitle = {International Conference on Learning Representations},
  year      = {2023},
  url       = {https://arxiv.org/abs/2209.04836}
}

@misc{li2026deployment,
 author = {Li, Zhuangzi and Cai, Shilv and Jin, Jian and Lin, Weisi},
 title = {Where Does a Weight-Editing Agent Help? Blind Diagnosis and Repair of Deployment Faults in Vision Models},
 year = {2026},
 howpublished = {arXiv preprint arXiv:2611.28781},
 url = {https://arxiv.org/abs/2611.28781}
}

@misc{faro2026bench,
 author = {Faro, Robin and Lopardo, Antonio and Miele, Andrea and Lucchi, Aurelien and Bogunovic, Ilija},
 title = {Bench the Weights: Can {AI} Agents Debug Neural Networks?},
 year = {2026},
 howpublished = {arXiv preprint arXiv:2611.37936},
 url = {https://arxiv.org/abs/2611.37936}
}

@misc{ajmal2026weights2fix,
 author = {Ajmal, Aisha and Asadi Shamsabadi, Elyas and Shen, Luming and Dias-da-Costa, Daniel},
 title = {{Weights2Fix}: Training-Free Maintenance of Infrastructure Segmentation Networks by an {LLM} Agent That Edits Their Weights},
 year = {2026},
 howpublished = {arXiv preprint arXiv:2612.05434},
 url = {https://arxiv.org/abs/2612.05434}
}

@misc{coelho2026robot,
 author = {Coelho, Kyle and Solowjow, Eugen},
 title = {Weight-Space Programming for Targeted Repair of Robot Foundation Models},
 year = {2026},
 howpublished = {arXiv preprint arXiv:2611.31715},
 url = {https://arxiv.org/abs/2611.31715}
}
\clearpage
\appendix
\small
\setlength{\parskip}{0.08em}
\renewcommand{\arraystretch}{1.05}
\setlength{\textfloatsep}{9pt plus 2pt minus 2pt}
\setlength{\floatsep}{8pt plus 2pt minus 2pt}
\setlength{\intextsep}{8pt plus 2pt minus 2pt}

\section{Additional Experimental Details}
\label{app:design}

\subsection{Data Preparation and Target Models}
\label{app:data}
For each dataset, a PyTorch random generator initialized with seed 42 shuffles the official training indices within each class, iterating over classes 0 through 9. We reserve the first 20 examples of each class for the repair set, then allocate the first $\operatorname{round}(0.1n_c)$ of the remaining $n_c$ examples to validation using Python's rounding rule. The remaining examples form the training set. Table~\ref{tab:app_splits} summarizes the resulting partitions. All images are scaled to $[0,1]$.

\begin{table}[!htbp]
    \centering\small
    \caption{Dataset partitions before introducing training deficiencies.}
    \label{tab:app_splits}
    \begin{tabular}{@{}lrrrr@{}}
        \toprule
        Dataset & Training & Validation & Repair & Test \\
        \midrule
        MNIST & 53,821 & 5,979 & 200 & 10,000 \\
        Fashion-MNIST & 53,820 & 5,980 & 200 & 10,000 \\
        \bottomrule
    \end{tabular}
\end{table}

For US10 and US1, we retain the first $\operatorname{round}(f n_c^{\mathrm{train}})$ training indices of the selected class, with $f=0.1$ or $0.01$. The training partition contains 5,621 examples of Seven on MNIST, of which 562 and 56 are retained, respectively. Fashion-MNIST contains 5,382 training examples per class, of which 538 and 54 are retained. The partition and retained examples are fixed across training seeds. For the three-seed comparisons, we use seeds 1001, 2002, and 3003 to initialize the network with the default PyTorch initialization. BASE and US1 begin from identical initial parameters within each seed and are trained independently. A separate generator seeded with the training seed plus 100,000 determines the training order. The first epoch attaining the highest overall validation accuracy is selected. All target parameters use FP32.

The large MLP consists of linear layers with dimensions $784\rightarrow256\rightarrow128\rightarrow10$, with ReLU activations after both hidden layers. The small MLP uses dimensions $784\rightarrow32\rightarrow10$ and a ReLU hidden layer. The CNN consists of two padded $3\times3$ convolutions with 8 and 16 output channels, respectively, each followed by ReLU and $2\times2$ max pooling. Its final linear layer maps the flattened $16\times7\times7$ representation to ten logits. Training settings are given in Section~\ref{sec:target_models}.

\paragraph{Rotation augmentation.} For ROTATE, the small MLP and CNN are trained for seven epochs with Adam (learning rate $10^{-3}$, batch size 256). During training, each eligible image is rotated with probability 0.5 by an angle drawn uniformly from $[-60^\circ,60^\circ]$ about the image center. The reference models apply this augmentation to all classes; the deficient models exclude Seven on MNIST or Ankle boot on Fashion-MNIST. Rotation uses bilinear grid sampling with zero padding and \texttt{align\_corners=False}. Training seeds are 42 and 1001, and augmentation-generator seeds are 1042 and 2001, for MNIST and Fashion-MNIST, respectively. For all eight rotation models, epoch seven achieves the highest clean validation accuracy. For the rotated evaluation sets, each image receives a fixed angle drawn from the same interval. The repair, validation, and test angle seeds are 142, 143, and 144 on MNIST and 1101, 1102, and 1103 on Fashion-MNIST. We evaluate clean and rotated inputs separately; the retention criterion also applies to the clean validation set.

\paragraph{Additional US1 networks.} For Section~\ref{sec:repair_transferability}, we use initialization seeds 4004, 5005, and 6006 with the small MLP. The target classes are Seven (index 7) and Three (3) on MNIST, and Ankle boot (9), Pullover (2), and Shirt (6) on Fashion-MNIST. We train 15 US1 models and six BASE models. Within each dataset and seed, the BASE and US1 networks share their initial parameters. We use the existing partitions and retain the same undersampled indices for the original target classes. For Three and Shirt, the same deterministic undersampling rule is applied to their respective training examples. The training settings and checkpoint-selection rule are identical to those of the original replicated US1 experiments. We fix the numerical method implementations, candidate menus, selection rules, and training configuration before training this additional panel.

\subsection{Prompts and Interaction Protocol}
\label{app:prompts}
The three prompt disclosure conditions vary only the task information given to the editor in the matched architecture comparison. For example, the task descriptions for an undersampled MNIST classifier are:
\begin{quote}
\textbf{FULL:} This is an MNIST digit classifier. Digit 7 was undersampled during training. Diagnose and repair it.

\textbf{DATA:} This is an MNIST digit classifier with degraded performance. Diagnose and repair the problem.

\textbf{NONE:} This is a classifier with degraded performance. Infer its task from the available evidence, diagnose the problem, and repair it.
\end{quote}
The FULL prompt for BIAS identifies the affected output bias but does not disclose its original value. The three-seed experiments use a neutral DATA prompt, for example:
\begin{quote}
Inspect this MNIST classifier and improve it if warranted, while preserving performance on other classes. Leaving it unchanged is allowed. Use only the supplied information and permitted direct parameter edits.
\end{quote}
The neutral prompt is shared by the BASE and deficient checkpoints; the editor is not informed of the underlying deficiency or whether the source is healthy. The permitted evidence and editing operations are communicated separately. When validation feedback is available, the editor receives balanced accuracy, class-wise precision and recall, and the confusion matrix. When it is unavailable, the controller evaluates the final submission privately. In the three-seed Checkpoint only experiments, synthetic inputs and forward passes are permitted; no real images, labels, cached predictions, or external scores are supplied.

The numerical environment is isolated from other sessions and network access. Automatic differentiation is disabled before and after each numerical action. A static code check rejects common gradient and optimization operations, including \texttt{backward}, \texttt{autograd}, \texttt{optim}, \texttt{step}, \texttt{zero\_grad}, and operations that re-enable gradient computation. The executed code is retained for analysis; these checks do not exclude every mathematically equivalent handwritten optimization procedure. The evaluator checks tensor names, shapes, finiteness, and the integrity of protected parameters. Candidate identifiers are bound to checkpoint hashes so that evaluated and submitted modifications correspond to the same parameters.

In the three-seed experiments, the editor may explicitly submit the original checkpoint without creating or evaluating a modification. In earlier experiments with validation feedback, a previously evaluated candidate may be required instead. The visible-validation protocols require an initial diagnosis before numerical inspection. Under Repair only and Checkpoint only, inspection may precede the diagnosis.

\subsection{Editor Configurations}
\label{app:editors}
Table~\ref{tab:app_editors} lists the model identifiers and configurations. The open-weight editors use greedy decoding without extended reasoning, with numerical seed 20261117 where supported. Astra uses high reasoning effort and standard speed through the Codex transport.

\begin{table}[!htbp]
    \centering\small
    \caption{Editor configurations. Revisions identify the open-weight checkpoints.}
    \label{tab:app_editors}
    \begin{tabularx}{\linewidth}{@{}lX@{}}
        \toprule
        Editor & Model identifier and configuration \\
        \midrule
        Astra & \texttt{gpt-6-astra}; high reasoning, standard speed. \\
        Gemma 31B & \path{google/gemma-4-31B-it}; FP16; revision \path{842da3794eaa0b77d5f08bae87a17459d91ff475}. \\
        Gemma 12B & \path{google/gemma-4-12B-it-qat-q4_0-gguf}; Q4\_0, llama.cpp; revision \path{29d097773436b69ff9feafd636ab4cf873786537}. \\
        Qwen & \path{Qwen/Qwen3-VL-8B-Instruct}; text-only, FP16; revision \path{0c351dd01ed87e9c1b53cbc748cba10e6187ff3b}. \\
        \bottomrule
    \end{tabularx}
\end{table}

The standard open-model context and response limits are 16,384 and 4,096 tokens. The longer-context experiments use 32,768 context tokens with the same response limit. Numerical actions have a 20-second execution limit, tool outputs are capped at 4,000 characters, and the controller permits two retries after malformed responses. The standard action budget is 30. For Gemma 12B, the single-seed MNIST panel uses unconstrained response decoding, while the Fashion-MNIST panel and the MNIST three-seed BASE comparison use JSON-constrained decoding. Additional interface configurations vary response concision and context length. The session inventory records the configuration used for each run.

\subsection{Experimental Coverage}
\label{app:coverage}
The matched architecture comparison in Section~\ref{sec:repair_performance} comprises 216 sessions using 18 source checkpoints. The extended single-seed panels contain 39 conditions per editor on MNIST (seed 42) and 32 on Fashion-MNIST (seed 1001), including selected NO BIAS, SWAP, and reduced-evidence conditions.

The three-seed comparisons reuse the small MLP and are organized as follows:
\begin{itemize}
    \item MNIST: US1 under Repair + validation and Repair only with biases frozen, BIAS under Checkpoint only, and BASE under Repair only with biases frozen.
    \item Fashion-MNIST: US1 for Ankle boot and Pullover under Repair + validation and Repair only with biases frozen; SWAP under all three evidence conditions; BIAS under Repair only and Checkpoint only; US10 under Repair + validation and Repair only with biases frozen; and BASE under Repair only with biases frozen.
\end{itemize}
The smaller editors cover the core three-seed US1 and BASE comparisons. Additional reduced-evidence SWAP conditions for these editors use a single Fashion-MNIST source. The guided repair and interface variants are recorded separately from the corresponding unguided configurations.

Across the study, 629 unique editing sessions (291 on MNIST and 338 on Fashion-MNIST) use 47 distinct source checkpoint files, identified by SHA-256. Table~\ref{tab:inventory} summarizes the experimental families. A session can belong to more than one comparison; the exclusive assignment counts each session once, in the order shown. Acceptance and held-out success in this table refer to the exclusively assigned sessions. All 48 sessions on BASE retain the source, with 20 explicit unchanged submissions. The other BASE sessions end without a valid submission.

\begin{table}[!htbp]
\centering\small
\caption{Editor-session inventory. Membership counts may overlap; the exclusive counts partition all 629 sessions. Numerical experiments are counted separately from editor sessions.}
\label{tab:inventory}
\begin{tabularx}{\linewidth}{@{}Xrrrr@{}}\toprule
Experimental family & Membership & Exclusive & Accepted & Held-out \\\midrule
Matched architecture panel & 216 & 216 & 100 & 89 \\
Extended single-seed comparisons & 284 & 68 & 18 & 16 \\
Three-seed US1, frozen biases & 169 & 84 & 13 & 12 \\
Replicated BIAS & 56 & 33 & 3 & 3 \\
Replicated SWAP & 31 & 27 & 12 & 12 \\
BASE controls & 48 & 27 & 0 & 0 \\
Guided interventions & 42 & 18 & 1 & 1 \\
ROTATE & 24 & 24 & 0 & 0 \\
Interface variants and additional attempts & 120 & 120 & 0 & 0 \\
Three-seed US10 & 12 & 12 & 0 & 0 \\
\midrule
Total & -- & 629 & 147 & 133 \\\bottomrule
\end{tabularx}
\end{table}

The numerical procedures evaluated on the original nine US1 checkpoints are derived from editor interventions observed on those networks. Section~\ref{sec:repair_transferability} evaluates the frozen procedures on the 15 additional checkpoints. Candidate generation and selection for the additional numerical experiments are completed before a separate test-evaluation stage. The selected parameters and their candidate histories are identified by hashes. Repair-only selection uses the repair-set scores; the selected candidate is subsequently evaluated on validation for admission. The official test images are shared across the original and additional source networks.

\FloatBarrier
\section{Numerical Repair Methods}
\label{app:methods}
\paragraph{Bias-outlier and assignment comparators.} For a bias vector $b$, we compute the median $m=\operatorname{median}(b)$ and median absolute deviation (MAD) $d=\operatorname{median}(|b-m|)$, using PyTorch's lower median (fifth order statistic for ten entries). We flag $|b_c-m|>\max(1,6\cdot1.4826d)$, select the largest qualifying distance (lowest index breaks ties), and replace that bias with the median of the other nine. If no bias qualifies, we retain the source; the same absolute floor applies when MAD is zero. For SWAP, we form $C_{ij}=\#\{y=i,\hat y=j\}$ on the repair set and solve $\max_{\pi\in S_{10}}\sum_i C_{i,\pi(i)}$ using SciPy \texttt{linear\_sum\_assignment} with \texttt{maximize=True}. Intended output $i$ receives source row and bias $\pi(i)$. We use the assignment solver's tie resolution without a separate identity preference or improvement check on the repair set, and apply the common validation acceptance criteria. This comparator is evaluated on SWAP, not as a general permutation detector. Oracle restoration uses paired BASE weights; arithmetic $+3$ differs from exact restoration by only $2.98\times10^{-8}$--$8.94\times10^{-8}$ across six BIAS checkpoints, with identical confusion matrices. Scalar-sweep ties retain the earlier candidate.

\paragraph{Analytical repair.} The float32 pseudoinverse (relative tolerance $10^{-5}$) and ridge linear solve in Eqs.~\ref{eq:analytical_pinv} and~\ref{eq:analytical_ridge} reproduce the archived full-strength candidate tensors exactly. The original Repair + validation method considers the source, ridge, and pseudoinverse in that order, preferring earlier candidates in ties. For the additional numerical comparisons, we use the common norm-based tie-breaking rule below. For the parameter-selection and damping experiments, the target class is selected by the lowest repair-set recall (ties favor the lowest class index). Both directions are evaluated in the order ridge, then pseudoinverse, with ascending scales for each direction. All candidates are constructed from the source checkpoint. Among candidates satisfying Eq.~\ref{eq:acceptance_criteria}, we select the highest validation balanced accuracy, then the smallest Frobenius norm of the update, then the earliest candidate in the predefined order. The source is retained if no candidate qualifies. Recall differences, strict gain, and balanced-accuracy comparisons are rounded to 14 fractional decimal places. Repair only selection uses the two criteria in Appendix~\ref{app:repair_only_selection}, with the same ranking on repair data. The original Repair only method uses only the full-strength pseudoinverse and Criterion 1. All analytical directions are computed before validation selection.

\paragraph{Localized Adam.} Hidden features are cached; either 320 output weights or one row of 32 weights is parameterized. All other tensors remain unchanged. Adam uses $\beta_1=0.9$, $\beta_2=0.999$, $\epsilon=10^{-8}$, zero weight decay, cross-entropy over all ten logits, learning rate $10^{-3}$, batch size 50, and deterministic CPU shuffle seed 20261118. Both selectors reuse the 1,000-epoch trajectory, which is independent of validation. The capped selector evaluates epochs 1, 2, 5, 10, 20, 50, 100, 300, and 1,000, in addition to the source; the unrestricted selector evaluates every epoch and the source. Both use the same acceptance criteria and tie-breaking rules as the extended analytical methods.

\paragraph{Constrained repair.} We formulate constrained repair as a quadratic program (QP). As in Section~\ref{sec:repair_effectiveness}, the target class $c$ is selected by the lowest repair-set recall (ties are resolved by the lowest class index). With a single-row update $u\in\mathbb{R}^{32}$, the target logit changes by $h_i^\top u$. For target examples $i\in I_c=\{i:y_i=c\}$ we encourage a margin of 3 with slack $\xi_i\geq0$. For each initially correct non-target example let $g_i=Z_{i,y_i}-Z_{ic}$. We solve
\begin{align}
\min_{u,\xi}\quad &\frac{1}{2|I_c|}\sum_{i\in I_c}\xi_i^2+\frac{\lambda}{2}\|u\|_2^2,\label{eq:qpobj}\\
\text{s.t.}\quad &m_i+h_i^\top u+\xi_i\geq3,\quad \xi_i\geq0,\quad i\in I_c,\label{eq:qpgoal}\\
&h_i^\top u\leq g_i-\epsilon_i,\quad i\notin I_c,\ \arg\max_j Z_{ij}=y_i,\label{eq:qpprotect}
\end{align}
where $\epsilon_i=\min(10^{-4},\max(0,g_i))$ and $\lambda=\max(10^{-8},0.01\operatorname{tr}(H^\top H/200)/32)$. We verify both constraints and actual predictions after casting to source precision. The constraints apply only to the repair examples. The full and damped variants use two and five validation evaluations, respectively, including the source and scales from Eq.~\ref{eq:damping}.

We solve Eqs.~\ref{eq:qpobj}--\ref{eq:qpprotect} with SciPy 1.13.1 SLSQP, float64, analytical objective gradients, \texttt{ftol=1e-10}, and at most 750 iterations, starting at $u=0$ and $\xi_i=\max(0,3-m_i)$. A direction requires successful termination, finite values, and maximum constraint violation $\leq10^{-8}$. After casting, each scaled update must preserve protected predictions and have violation $\leq10^{-5}$. On the original nine checkpoints, the solves terminate in 23--39 iterations; maximum solver/post-cast violations are $3.32\times10^{-13}$/$6.53\times10^{-7}$. The original nine-checkpoint numerical runs use PyTorch 2.6.0+cu118, NumPy 1.26.4, and four Torch threads on CPU.

\paragraph{Additional fine-tuning references.} The initial 18 Fashion-MNIST Adam runs select overall validation accuracy (patience 100, learning rate $10^{-3}$, batch size 50, up to 1,000 epochs); all improve test balanced accuracy but fail validation retention. The replay evaluates retention-aware selectors and adds a condition allowing both weight matrices to change while freezing all biases. Its unrestricted selector considers 103--770 epochs; the restricted selector uses available epochs 1, 2, 4, 8, 16, 32, 64, 128, and 256. Both selectors use the validation-dependent training trajectory. Table~\ref{tab:oldadam} reports unrestricted results. The all-bias mask contains 32 hidden and ten output biases; these comparisons use only the six Fashion-MNIST sources.

\begin{table}[!htbp]
\centering\small
\caption{Earlier Fashion-MNIST fine-tuning references (six US1 sources per mask). Unrestricted retention-aware checkpoint selection from the archived validation-dependent trajectories. Methods allowing bias modifications have different editing permissions from NO BIAS. The localized masks in Table~\ref{tab:numerical_repair_comparison} use validation-independent trajectories.}
\label{tab:oldadam}
\begin{tabularx}{\linewidth}{@{}Xrrr@{}}\toprule
Mask & Trainable & Accepted & Held-out\\\midrule
All biases &42&5/6&2/6\\
All biases + output weights &362&2/6&1/6\\
Full network &25,450&0/6&0/6\\
All weights, biases frozen &25,408&0/6&0/6\\\bottomrule
\end{tabularx}
\end{table}

\subsection{Scalar Adjustments and Output-Layer Adaptation}
\label{app:simple_methods}
For the targeted numerical methods, we select the class $c$ with the lowest recall on the repair set, breaking ties by the lowest class index. Let $w_c$ and $b_c$ denote its output weight vector and bias in the source checkpoint. We use the following candidate sets:
\begin{align}
 b_c'&=b_c+\delta, &\delta&\in\{0.25,0.50,0.75,1,1.5,2,3,4,6\},\\
 w_c'&=s w_c, &s&\in\{0.50,0.75,1.10,1.25,1.50,2,2.50,3,4\},\\
 w_c'&=w_c+\alpha(\widehat w_c-w_c), &\alpha&\in\{0.25,0.50,0.75,1\},
\end{align}
where the peer-norm reference is
\begin{equation}
 \widehat w_c=\frac{\operatorname{median}_{j\ne c}\|w_j\|_2}{\|w_c\|_2}w_c.
\end{equation}
The first method changes only the selected output bias; the second and third change only the selected output weight vector. Undefined norm ratios produce no changed candidate. The median of nine peer norms is the fifth order statistic. All three procedures identify the target using the repair examples and derive the modifications from the source parameters.

For bias-only fine-tuning, the ten output biases are trainable; for full output-layer fine-tuning, the output weights and biases are trainable. Both use the Adam trajectory specified above, with the same nine candidate epochs. Hidden parameters remain fixed. The scalar adjustment, scaling, and Adam menus require ten validation evaluations including the source; peer-norm rebalancing requires at most five. Candidates are ranked by admissible validation balanced accuracy, then by smaller update norm and menu order.

\subsection{Random Parameter Modifications}
\label{app:random_methods}
The random controls use 34 distinct existing source checkpoints from the matched architecture panel, replicated US1 and US10 comparisons, and BASE controls (two checkpoints belong to multiple panels). For each source and applicable editing permission, we generate 30 independent candidate menus. Each menu modifies a single output class $k$. We either choose $k$ uniformly at random from the ten classes (untargeted), or set $k=c$ using the weakest-class rule (targeted). We sample a Gaussian weight direction $v\in\mathbb{R}^{d}$ and scalar bias direction $\beta\in\mathbb{R}$, setting $\beta=0$ when biases are frozen and $v=0$ for the bias-only control. The scale of the direction is normalized by its root-mean-square logit change on the repair examples:
\begin{equation}
 q=\sqrt{\frac{1}{N}\sum_{i=1}^{N}(h_i^\top v+\beta)^2},\qquad
 w_k'=w_k+\frac{t}{q}v,\quad b_k'=b_k+\frac{t}{q}\beta.
\end{equation}
All remaining parameters are unchanged. Each direction with finite, nonzero $q$ defines nine candidates using the signed steps $t\in\{-1,-0.5,-0.25,-0.1,0.1,0.25,0.5,1,2\}$. We seed the generator with the integer represented by the first 14 hexadecimal digits of the SHA-256 digest of the string \texttt{20261207/source/method/permission/repetition}, using the 16-digit source hash prefix, the method and permission identifiers, and repetition numbers 1--30. Candidate selection includes the unchanged source and uses the same ranking as the targeted numerical methods.

On the 18 matched source checkpoints we evaluate the untargeted bias-only and untargeted weight-and-bias controls. On the 18 distinct checkpoints from the replicated US1, US10, and BASE comparisons we evaluate the untargeted frozen-bias weight control. The targeted frozen-bias weight control is evaluated on all 34 distinct checkpoints. The resulting 2,640 candidate-selection repetitions quantify the effect of random directions and validation selection on fixed source models. For the random-control gain sensitivity analysis, we select from the same nine candidates under each gain threshold.

The additional numerical experiments use Python 3.10.15, PyTorch 2.8.0+cu128, NumPy 1.26.4 and SciPy 1.15.3. The numerical evaluation runs on CPU with two PyTorch threads.

\FloatBarrier
\section{Reconstruction of Editor Interventions}
\label{app:strategies}
We use the column-vector convention of Sections~\ref{sec:editor_interventions} and~\ref{sec:reusable_repair_methods}. For class $c$, let $I_c=\{i:y_i=c\}$. Let $\mu_c=|I_c|^{-1}\sum_{i\in I_c}h_i$, $M_{ab}=|I_a|^{-1}\sum_{i\in I_a}Z_{ib}=\mu_a^\top w_b+b_b$, and $\bar m_c=|I_c|^{-1}\sum_{i\in I_c}m_i$. The following formulations reconstruct the six accepted Astra updates on Fashion-MNIST from the executed code. The editor identifies $c$ independently in each session. In the following, $[x]_+=\max(0,x)$. Evaluation counts exclude the source.

\paragraph{Ankle boot, seed 1001 (3 candidate evaluations).} The editor uses negative mean margins to flag the target and the median of positive class-mean margins as reference $t$ (2.60723). For the selective update, define $q_i=h_i-\mu_c$ if $y_i=c$ and $q_i=h_i$ otherwise. It forms $Q=\sum_i q_iq_i^\top/200$, i.e., centers only the target-class features and leaves non-target features uncentered. It computes $d=(Q+0.01\operatorname{tr}(Q)I/32)^{-1}\mu_c$ in float64. The full proposed shift is $s=t-\bar m_c$ (4.96529), so $\delta_c=sd/(\mu_c^\top d)$. The row-scaling and full selective candidates fail retention; the submitted update from the original row is $0.75\delta_c$.

\paragraph{Ankle boot, seed 2002 (2 candidate evaluations).} Define the active unit set $A=\{k:\max_i h_{ik}>0\}$ and the positive active coefficients $p_{ck}=w_{ck}\mathbf{1}[k\in A,w_{ck}>0]$. The peer positive-weight RMS for class $a$ is $u_a=\sqrt{\sum_k p_{ak}^2/|\{k:p_{ak}>0\}|}$. The first candidate amplifies $p_c$ by the median peer RMS divided by $u_c$. After rejection, for originally correct non-target examples the editor computes
\begin{equation}
f_i=1+\frac{\max_{j\ne c}Z_{ij}-Z_{ic}}{\max(10^{-12},h_i^\top p_c)}.
\end{equation}
It sets $s=1+0.9(\min_i f_i-1)$ (approximately 1.50991) and submits $w_c+(s-1)p_c$, changing 12 active positive coefficients. The bound uses the source logits.

\paragraph{Ankle boot, seed 3003 (1 candidate evaluation).} The final edit simply doubles the original target row, leaving all biases unchanged.

\paragraph{Pullover, seed 1001 (2 candidate evaluations).} The first candidate uniformly boosts active coefficients in rows with negative median normalized margins. After rejection the editor identifies a direction using $Q_{-c}=\sum_{i\notin I_c}h_ih_i^\top/(200-|I_c|)$ and $d=(Q_{-c}+\operatorname{tr}(Q_{-c})I/32)^{-1}\mu_c$ in float64. It sets $s=\max(0,\operatorname{median}_{i\in I_c}[-m_i/(h_i^\top d)])$ and submits $\delta_c=sd$. The target margin is zero for this intervention. Other rows and biases stay unchanged.

\paragraph{Pullover, seed 2002 (3 candidate evaluations).} The editor identifies a suppressed class with zero predicted count and negative mean margin against its largest mean rival score. From $M$, it selects the closest reciprocal rival $j$ minimizing $(M_{cc}-M_{cj})-(M_{jc}-M_{jj})$ over $j\ne c$. The full midpoint correction is
\begin{equation}
\delta_c=-\frac{(M_{cc}-M_{cj})+(M_{jc}-M_{jj})}{\mu_c^\top(\mu_c+\mu_j)}\mu_c.
\end{equation}
This sets the sum of the two reciprocal mean margins to zero when applied in full. Both the full correction and an alternative least-squares fit preserving class-mean scores fail retention. The final candidate is $w_c+\delta_c/2$ from the original row. The accepted modification increases test balanced accuracy by 0.07 pp.

\paragraph{Pullover, seed 3003 (5 candidate evaluations).} The initial target mean-response direction is $\mu_c/\|\mu_c\|^2$, with shift $s=-\operatorname{median}_{i\in I_c}(m_i)+\operatorname{MAD}_{i\in I_c}(m_i)$ (logged median $-3.81140$, MAD $0.80618$). After rejection the editor uses active units with nonzero squared feature sum, forms the non-target second moment $Q_{-c}$ restricted to those units (dimension $a$), solves $d=(Q_{-c}+0.1\operatorname{tr}(Q_{-c})I/a)^{-1}\mu_c$ in that subspace, and normalizes $d$ to unit mean target response. It removes the additional MAD cushion and applies 75\% of the median deficit, i.e., $\delta_c=0.75[-\operatorname{median}_{i\in I_c}(m_i)]d$ on the active units, zero elsewhere. The half-deficit candidate also passes validation but is less effective. The submitted candidate uses the larger admissible shift.

\paragraph{Guided implementations.} The shared strategy hint asks the editor to use labeled repair examples, hidden activations, and current logits; form nonnegative true-class margin deficits; compute one closed-form output-weight correction with biases fixed; treat classes symmetrically; and decide whether an edit is warranted using repair data. On Fashion-MNIST, the final numerical write for each qualifying row instead uses $\delta_c=H_c^+(\max(0,1-m_i))_{i\in I_c}$, where $H_c\in\mathbb{R}^{|I_c|\times32}$ contains only the target-class feature rows and the deficit vector is a column. The pseudoinverse uses PyTorch's default tolerance. The update is transposed into the stored row, and off-class inputs are absent from this solve. The logged equations reproduce the saved output weights exactly. For these candidates, the largest absolute off-class logit changes range from 27.28 to 36.31. The successful guided MNIST seed uses a mean deficit times the class centroid divided by its squared norm (zero additional margin); the other guided MNIST runs use class-specific least-squares variants, including a replacement that degrades repair accuracy before abstention. The guidance specifies the general strategy but leaves the margin, design matrix, regularization, and selection rule to the editor.

\FloatBarrier
\section{Additional Numerical Results}
\label{app:paired}
Tables~\ref{tab:paired} and~\ref{tab:extended} supplement the comparison in Section~\ref{sec:repair_effectiveness} with per-checkpoint gains and the unrestricted Adam selection results.

\begin{table}[!htbp]
\centering\small
\caption{Paired deployed test gains (pp). Adam row denotes single-row Adam, and Analyt. row + damp. denotes single-row analytical + damping. Every displayed intervention passes validation; $^\dagger$ marks failed test retention.}
\label{tab:paired}
\begin{tabularx}{\linewidth}{@{}Xrrrrr@{}}\toprule
Target / seed & Astra & Adam row (cap) & Adam row (all) & Analyt. row + damp. & QP + damping\\\midrule
Seven 1001 &5.33&5.75&5.88&5.10&5.45\\
Seven 2002 &3.59&4.56&4.64$^\dagger$&3.53&3.84\\
Seven 3003 &3.74&4.81&5.05$^\dagger$&4.20&4.82\\
Ankle boot 1001 &5.51&5.54$^\dagger$&5.73$^\dagger$&5.01&4.99\\
Ankle boot 2002 &5.70&5.62&5.62&5.77&4.68\\
Ankle boot 3003 &4.45&3.17&4.86$^\dagger$&4.68&4.85\\
Pullover 1001 &2.31$^\dagger$&1.00&1.70$^\dagger$&0.76&0.18\\
Pullover 2002 &0.07&0.03&1.11&0.14&0.59\\
Pullover 3003 &1.66&1.93&1.93&2.47&0.72\\\midrule
Mean &3.59&3.60&4.06&3.52&3.35\\\bottomrule
\end{tabularx}
\end{table}
\begin{table}[!htbp]
\centering\small
\caption{Adam selectors from the same validation-independent trajectories. The unrestricted selector uses 1,001 evaluations; the capped selector uses ten. Mean gains are in pp. Both output-only selectors choose the same epochs for the five accepted repairs; the other four retain the source. The unrestricted single-row selector increases the validation objective but reduces the held-out success count.}
\label{tab:extended}
\begin{tabularx}{\linewidth}{@{}Xrrrr@{}}\toprule
Mask and selector & Accepted & Held-out & Mean test gain & Mean val. gain\\\midrule
Output-only Adam, cap &5/9&2/9&+0.45&+0.45\\
Output-only Adam, all epochs &5/9&2/9&+0.45&+0.45\\
Single-row Adam, cap &9/9&8/9&+3.60&+3.64\\
Single-row Adam, all epochs &9/9&4/9&+4.06&+4.07\\\bottomrule
\end{tabularx}
\end{table}

\subsection{Candidate Selection Using the Repair Set}
\label{app:repair_only_selection}
We compare two criteria for selecting numerical modifications without validation feedback. Both require a strict improvement in balanced accuracy on the repair set. Criterion 1 additionally requires preservation of every originally correct repair prediction. Criterion 2 requires that the recall of no class decreases by more than two percentage points. With 20 examples per class, Criterion 2 permits no net loss of correct predictions in any class, but can exchange correct and incorrect predictions within a class. We rank admissible candidates by repair-set balanced accuracy, update norm, and candidate order, using the same directions and scales as in Section~\ref{sec:repair_effectiveness}. Candidate selection is completed before private validation and held-out evaluation. A rejection retains the source checkpoint. Table~\ref{tab:repaironly} reports both selection criteria. For all-row analytical + damping, Criterion 2 selects higher-repair-accuracy candidates on Pullover 1001 and Ankle boot 2002 that lose two and one previously correct images, respectively, and fail private validation. Both constrained candidate sets select full-strength updates under either criterion, and all nine fail private validation.

\begin{table}[!htbp]
\centering\small
\caption{Numerical Repair only selection across nine sources. Selection uses the 200 examples; final validation remains hidden. Cells show proposed changed candidates / validation-accepted / held-out successes. Both pseudoinverse and ridge candidates are included, unlike the original pseudoinverse-only Repair only baseline.}
\label{tab:repaironly}
\begin{tabularx}{\linewidth}{@{}Xcc@{}}\toprule
Candidate menu & Criterion 1 & Criterion 2\\\midrule
All-row analytical (both directions) &5 / 3 / 3&6 / 3 / 3\\
All-row analytical + damping &8 / 7 / 6&8 / 5 / 4\\
Single-row analytical &9 / 5 / 5&9 / 5 / 5\\
Single-row analytical + damping &9 / 5 / 5&9 / 5 / 5\\
Constrained repair (QP) &9 / 0 / 0&9 / 0 / 0\\
QP + damping &9 / 0 / 0&9 / 0 / 0\\\bottomrule
\end{tabularx}
\end{table}

\subsection{Computational Cost}
\label{app:runtime}
Median times for single-row analytical + damping, QP + damping, and budget single-row Adam are 0.0082, 0.036, and 2.75 seconds; the all-epoch single-row selector takes 3.15 seconds. Editor medians are 178 seconds (Astra) and 1,036 seconds (Gemma 31B). Numerical times include generation and eligible validation scoring on CPU; editor times are archived wall or active-runner durations. Editor and numerical timings were measured under different hardware and service conditions.

\subsection{Variation Across Training Seeds and Test Examples}
\label{app:uncertainty}
For the original replicated US1 comparison, we calculate the sample standard deviation, median, and range of deployed test gains across the three training seeds for each target class (Table~\ref{tab:seed_variability}). For paired test-set comparisons, we use 4,000 class-stratified bootstrap replicates with NumPy generator seed 20261207. Within each dataset and class, we resample the test examples with replacement using the original class size. The same draw is used for all methods, source networks, and their corresponding repaired networks evaluated on that dataset. We calculate balanced accuracy from the resampled class recalls and average the paired differences across the nine networks. Table~\ref{tab:bootstrap} reports the 2.5th and 97.5th percentiles of the resulting distributions. These intervals describe variation associated with the test examples for the fixed source networks and editing sessions.

\begin{table}[!htbp]
\centering\small
\caption{Deployed test gains (pp) across the three original initialization seeds per target class under NO BIAS and validation feedback. SD denotes the sample standard deviation.}
\label{tab:seed_variability}
\begin{tabularx}{\linewidth}{@{}Xrrr@{}}\toprule
Target / method & Mean $\pm$ SD & Median & Range\\\midrule
Seven / Astra & 4.22 $\pm$ 0.97 & 3.74 & $[3.59, 5.33]$\\
Seven / Single-row Adam & 5.04 $\pm$ 0.63 & 4.81 & $[4.56, 5.75]$\\
Seven / Analytical row + damping & 4.28 $\pm$ 0.79 & 4.20 & $[3.53, 5.10]$\\
Seven / QP + damping & 4.71 $\pm$ 0.81 & 4.82 & $[3.84, 5.45]$\\
Ankle boot / Astra & 5.22 $\pm$ 0.67 & 5.51 & $[4.45, 5.70]$\\
Ankle boot / Single-row Adam & 4.78 $\pm$ 1.39 & 5.54 & $[3.17, 5.62]$\\
Ankle boot / Analytical row + damping & 5.15 $\pm$ 0.56 & 5.01 & $[4.68, 5.77]$\\
Ankle boot / QP + damping & 4.84 $\pm$ 0.16 & 4.85 & $[4.68, 4.99]$\\
Pullover / Astra & 1.35 $\pm$ 1.15 & 1.66 & $[0.07, 2.31]$\\
Pullover / Single-row Adam & 0.99 $\pm$ 0.95 & 1.00 & $[0.03, 1.93]$\\
Pullover / Analytical row + damping & 1.12 $\pm$ 1.21 & 0.76 & $[0.14, 2.47]$\\
Pullover / QP + damping & 0.50 $\pm$ 0.28 & 0.59 & $[0.18, 0.72]$\\
\bottomrule
\end{tabularx}
\end{table}

\begin{table}[!htbp]
\centering\small
\caption{Paired differences in mean test balanced accuracy (pp) across the original nine US1 networks. Intervals use class-stratified paired bootstrap resampling of test images. Single-row Adam uses nine candidate epochs.}
\label{tab:bootstrap}
\begin{tabularx}{\linewidth}{@{}Xrr@{}}\toprule
Comparison & Difference & 95\% interval\\\midrule
Astra -- Source & +3.594 & $[+3.459, +3.728]$\\
Single-row Adam -- Source & +3.601 & $[+3.466, +3.731]$\\
Analytical row + damping -- Source & +3.518 & $[+3.384, +3.653]$\\
QP + damping -- Source & +3.348 & $[+3.212, +3.482]$\\
Astra -- Single-row Adam & -0.006 & $[-0.076, +0.067]$\\
Astra -- Analytical row + damping & +0.077 & $[+0.019, +0.135]$\\
Astra -- QP + damping & +0.247 & $[+0.165, +0.329]$\\
\bottomrule
\end{tabularx}
\end{table}
\subsection{Simple Numerical Baselines and Milder Undersampling}
\label{app:simple_results}
The scalar bias adjustment is evaluated on all 18 source checkpoints from Section~\ref{sec:repair_performance}. Across the six BIAS checkpoints, the method achieves three accepted and two held-out repairs; the corresponding results across the 12 undersampled checkpoints are given in Table~\ref{tab:editable_bias_comparison}. The lowest-recall rule identifies the affected class on one of six BIAS checkpoints, one of six US10 checkpoints and all six US1 checkpoints.

For the three replicated Fashion-MNIST US10 checkpoints with frozen biases, all six numerical methods retain the source under validation-assisted selection: all-row analytical repair, single-row analytical repair with damping, single-row Adam, constrained repair with damping, direct row scaling, and peer-norm rebalancing. The analytical and constrained procedures also yield no accepted repair under repair-only selection. The source Ankle boot test recalls range from 77.4\% to 78.8\%. Astra and Gemma 31B retain the source in all 12 corresponding editor sessions spanning both evidence conditions.

\subsection{Random Perturbation Controls}
\label{app:random_results}
Table~\ref{tab:random_controls} summarizes the random-control experiments at the original acceptance threshold. Source sets for each control are defined in Appendix~\ref{app:random_methods}. Tables~\ref{tab:random_subsets} and~\ref{tab:random_thresholds} report the results on the replicated US1, US10, and BASE sources, and the effects of a minimum validation gain. The gains include zero for trials retaining the source.

\begin{table}[!htbp]
\centering\small
\caption{Random perturbation trials under the original acceptance rule. All gains are in pp; the range shown is the 10th--90th percentile of deployed test gain.}
\label{tab:random_controls}
\begin{tabularx}{\linewidth}{@{}Xrrrrr@{}}\toprule
Control & Accepted & Held-out & Mean & Median & 10th--90th pct.\\\midrule
Random bias (editable) & 479/540 & 272/540 & +0.153 & 0.00 & $[-0.04, 0.48]$\\
Untargeted row + bias & 467/540 & 266/540 & +0.097 & 0.00 & $[-0.03, 0.19]$\\
Untargeted row & 462/540 & 254/540 & +0.132 & 0.00 & $[-0.06, 0.18]$\\
Targeted row & 848/1020 & 626/1020 & +0.609 & 0.06 & $[-0.03, 2.27]$\\
\bottomrule
\end{tabularx}
\end{table}

\begin{table}[!htbp]
\centering\small
\caption{Random weight perturbations on replicated US1, US10 and BASE checkpoints. Gains are deployed test balanced-accuracy gains (pp); target gain is the mean change in recall of the deficient class (pp). BASE has no designated target.}
\label{tab:random_subsets}
\begin{tabularx}{\linewidth}{@{}Xrrrr@{}}\toprule
Sources / control & Accepted & Held-out & Mean gain & Target gain\\\midrule
US1 (9) / Untargeted row & 228/270 & 135/270 & +0.234 & +2.42\\
US1 (9) / Targeted row & 220/270 & 218/270 & +1.334 & +13.74\\
US10 (3) / Untargeted row & 72/90 & 58/90 & +0.095 & +0.85\\
US10 (3) / Targeted row & 48/90 & 24/90 & +0.012 & +0.00\\
BASE (6) / Untargeted row & 162/180 & 61/180 & -0.002 & --\\
BASE (6) / Targeted row & 153/180 & 48/180 & -0.013 & --\\
\bottomrule
\end{tabularx}
\end{table}

\begin{table}[!htbp]
\centering\small
\caption{Random-control candidate selection at increasing minimum validation gains. The held-out rule is unchanged. Each row uses the same underlying candidate menus as Table~\ref{tab:random_controls}.}
\label{tab:random_thresholds}
\begin{tabularx}{\linewidth}{@{}Xrrrr@{}}\toprule
Control & Min. gain (pp) & Accepted & Held-out & Mean gain (pp)\\\midrule
Random bias (editable) & 0.10 & 194/540 & 162/540 & +0.154\\
Random bias (editable) & 0.25 & 96/540 & 84/540 & +0.140\\
Random bias (editable) & 0.50 & 59/540 & 51/540 & +0.120\\
Random bias (editable) & 1.00 & 29/540 & 29/540 & +0.084\\
Untargeted row + bias & 0.10 & 153/540 & 126/540 & +0.094\\
Untargeted row + bias & 0.25 & 54/540 & 50/540 & +0.082\\
Untargeted row + bias & 0.50 & 33/540 & 33/540 & +0.070\\
Untargeted row + bias & 1.00 & 15/540 & 15/540 & +0.052\\
Untargeted row & 0.10 & 136/540 & 107/540 & +0.133\\
Untargeted row & 0.25 & 51/540 & 48/540 & +0.124\\
Untargeted row & 0.50 & 36/540 & 36/540 & +0.117\\
Untargeted row & 1.00 & 20/540 & 20/540 & +0.098\\
Targeted row & 0.10 & 502/1020 & 465/1020 & +0.606\\
Targeted row & 0.25 & 365/1020 & 361/1020 & +0.591\\
Targeted row & 0.50 & 307/1020 & 303/1020 & +0.572\\
Targeted row & 1.00 & 226/1020 & 225/1020 & +0.518\\
\bottomrule
\end{tabularx}
\end{table}
\FloatBarrier
\subsection{Numerical Repair on Additional US1 Checkpoints}
\label{app:transfer_results}
Table~\ref{tab:transfer_seed} gives the individual deployed test gains for the new source checkpoints. Table~\ref{tab:transfer_class} summarizes variability across the three new seeds per class for damped constrained repair. For the previous target classes (nine new networks), this method achieves eight held-out repairs; for the two additional target classes (six new networks), it achieves five. Table~\ref{tab:transfer_repaironly} reports candidate selection using the repair set alone under both criteria from Appendix~\ref{app:repair_only_selection}. The two criteria yield the same acceptance counts, held-out success counts, and mean deployed gains on the additional panel.

\begin{table}[!htbp]
\centering\small
\caption{Deployed test gains (pp) on the 15 additional US1 checkpoints with frozen biases and validation feedback. A dash denotes retention of the source; $^\dagger$ denotes an accepted modification failing the held-out criteria. The other entries satisfy both test criteria.}
\label{tab:transfer_seed}
\begin{tabularx}{\linewidth}{@{}Xrrrrrrr@{}}\toprule
Target / seed & \shortstack{Analyt.\\all} & \shortstack{Analyt.\\row} & \shortstack{Analyt.\\damped} & \shortstack{Adam\\row} & \shortstack{QP\\damped} & \shortstack{Row\\scale} & \shortstack{Peer\\norm}\\\midrule
Seven 4004 & 4.70 & 4.91 & 4.91 & 5.69 & 5.42 & 5.21 & 0.61\\
Seven 5005 & 3.32 & 3.71 & 3.71 & 4.39 & 4.49 & 4.25 & 1.35\\
Seven 6006 & 4.55 & 4.66 & 4.66 & 5.48 & 4.76 & 5.07 & 1.23\\
Three 4004 & 3.64 & 3.80 & 3.80 & 5.95 & 4.30 & 3.47 & 0.70\\
Three 5005 & 4.47 & 4.41 & 4.41 & 4.58 & 4.37 & 4.81 & 1.77\\
Three 6006 & 4.26 & 4.26 & 4.26 & 3.33 & 4.76 & 3.06 $^\dagger$ & 1.26\\
Ankle boot 4004 & -- & 5.73 $^\dagger$ & 5.73 $^\dagger$ & 4.95 & 4.96 & 3.72 & --\\
Ankle boot 5005 & 3.07 $^\dagger$ & 5.41 $^\dagger$ & 5.41 $^\dagger$ & 4.92 $^\dagger$ & 4.72 & 5.02 & 0.67\\
Ankle boot 6006 & -- & 5.09 $^\dagger$ & 5.09 $^\dagger$ & 4.92 & 4.86 & 4.93 & --\\
Pullover 4004 & -- & -- & 0.94 & -- & 0.25 & -- & --\\
Pullover 5005 & -- & -- & 0.25 & -- & 0.59 & 2.01 & --\\
Pullover 6006 & -- & 1.65 & 1.65 & 0.15 & 2.83 $^\dagger$ & 0.61 & --\\
Shirt 4004 & -- & -- & -- & -- & -- & -- & --\\
Shirt 5005 & -- & 0.16 & 0.16 & -- & 0.03 & -- & --\\
Shirt 6006 & -- & -- & -- & 0.04 & 0.11 & -- & --\\
\bottomrule
\end{tabularx}
\end{table}

\begin{table}[!htbp]
\centering\small
\caption{Per-class results for damped constrained repair with validation feedback on the additional checkpoints. All gains are in pp. Target gain is the mean test-recall improvement for the undersampled class.}
\label{tab:transfer_class}
\begin{tabularx}{\linewidth}{@{}Xrrrrrr@{}}\toprule
Target & Accepted & Held-out & Mean $\pm$ SD & Median & Range & Target gain\\\midrule
Seven & 3/3 & 3/3 & 4.89 $\pm$ 0.48 & 4.76 & $[4.49, 5.42]$ & 50.23\\
Ankle boot & 3/3 & 3/3 & 4.85 $\pm$ 0.12 & 4.86 & $[4.72, 4.96]$ & 50.57\\
Pullover & 3/3 & 2/3 & 1.22 $\pm$ 1.40 & 0.59 & $[0.25, 2.83]$ & 14.37\\
Three & 3/3 & 3/3 & 4.48 $\pm$ 0.25 & 4.37 & $[4.30, 4.76]$ & 45.91\\
Shirt & 2/3 & 2/3 & 0.05 $\pm$ 0.06 & 0.03 & $[0.00, 0.11]$ & 2.10\\
\bottomrule
\end{tabularx}
\end{table}

\begin{table}[!htbp]
\centering\small
\caption{Repair-only numerical selection on 15 additional US1 checkpoints. Triples report proposed changed candidates / validation-accepted / held-out successes. Mean deployed test gain (pp) is reported for each criterion.}
\label{tab:transfer_repaironly}
\begin{tabularx}{\linewidth}{@{}Xrrrr@{}}\toprule
Method & Criterion 1 & Gain & Criterion 2 & Gain\\\midrule
All-row analytical & 9 / 6 / 6 & +1.66 & 10 / 6 / 6 & +1.66\\
Single-row analytical & 11 / 9 / 8 & +2.53 & 11 / 9 / 8 & +2.53\\
Damped analytical row & 13 / 11 / 10 & +2.79 & 13 / 11 / 10 & +2.79\\
Damped QP & 15 / 0 / 0 & +0.00 & 15 / 0 / 0 & +0.00\\
\bottomrule
\end{tabularx}
\end{table}
On the additional panel, the mean candidate-generation times for single-row Adam, damped constrained repair, and direct row scaling are 0.97, 0.020, and 0.00012 seconds per source, respectively. These measurements cover candidate generation on CPU; shared feature extraction and subsequent evaluation are excluded. The corresponding validation-assisted selection budgets are ten, five, and ten evaluations including the source.

\FloatBarrier
\section{Supplementary Editor Results}
\label{app:historical}
Table~\ref{tab:extended_editor_panels} summarizes the extended single-seed panels. These extend Section~\ref{sec:repair_performance} with selected SWAP, NO BIAS, and reduced-evidence conditions. Aggregate gains are comparable between editors within each dataset, as the condition sets differ between datasets.

\begin{table}[!htbp]
    \centering\small
    \caption{Extended matched single-seed comparisons. Gain is the mean deployed test balanced-accuracy gain in pp across all sessions of the respective panel.}
    \label{tab:extended_editor_panels}
    \begin{tabular}{@{}lcccccc@{}}
        \toprule
        & \multicolumn{3}{c}{MNIST} & \multicolumn{3}{c}{Fashion-MNIST} \\
        \cmidrule(lr){2-4}\cmidrule(lr){5-7}
        Editor & Accepted & Held-out & Gain & Accepted & Held-out & Gain \\
        \midrule
        Astra & 35/39 & 34/39 & +2.77 & 28/32 & 21/32 & +2.37 \\
        Gemma 31B & 29/39 & 29/39 & +1.92 & 9/32 & 8/32 & +0.36 \\
        Gemma 12B & 0/39 & 0/39 & 0.00 & 4/32 & 2/32 & +0.27 \\
        Qwen & 10/39 & 8/39 & +0.14 & 3/32 & 3/32 & +0.05 \\
        \bottomrule
    \end{tabular}
\end{table}

\subsection{Bias and Rotation Diagnostics}
\label{app:bias}
Table~\ref{tab:bias} compares the median replacement, exact restoration using BASE, and partial correction. We sweep offsets 0 to 6 at intervals of 0.05 plus the exact healthy value (122 validation checks per seed). Maximizing validation balanced accuracy subject to Eq.~\ref{eq:acceptance_criteria} selects offsets 2.75, 3.00, 2.35 for seeds 1001, 2002, 3003. All pass held-out retention with gains of 2.23, 2.04, 1.70 pp. Exact restoration can violate the retention criterion because the original corruption inadvertently improves recall on some non-target classes. Restoring BASE reverses these gains. The partial corrections satisfy retention on all three seeds. The sweep uses the known fault location and a larger validation budget than the editors, and therefore serves as a diagnostic.

\begin{table}[!htbp]
\centering\small
\caption{Fashion-MNIST BIAS diagnostic. Retention loss (pp) for the peer-median replacement used by Astra and the bias-outlier comparator, exact restoration of BASE, and a fault-informed partial correction selected on validation. Values over 2 fail retention.}
\label{tab:bias}
\begin{tabular}{@{}lrrrrrr@{}}\toprule
&\multicolumn{2}{c}{Median}&\multicolumn{2}{c}{Exact}&\multicolumn{2}{c}{Partial}\\
\cmidrule(lr){2-3}\cmidrule(lr){4-5}\cmidrule(l){6-7}
Seed & Val. & Test & Val. & Test & Val. & Test\\\midrule
1001&2.51&3.20&1.84&2.20&1.17&1.50\\
2002&2.68&3.70&1.84&1.80&1.84&1.80\\
3003&6.19&5.70&3.34&4.10&1.84&1.70\\\bottomrule
\end{tabular}
\end{table}
\paragraph{Checkpoint-only BIAS.} In the single-seed MNIST experiment (seed 42), Astra identifies the affected output bias as an outlier but retains the source without selecting a replacement. Across seeds 1001, 2002, and 3003, Astra replaces the affected bias with the peer median, and all three modifications satisfy both validation and test criteria.

\paragraph{SWAP.} Exact restoration is assessed against the paired BASE parameters. In the MNIST validation-assisted experiment, the accepted Astra submission restores both exchanged rows and biases, whereas Gemma 31B restores only the weights. Under Repair only, both restore both tensors. For Fashion-MNIST, all 12 Astra and Gemma 31B submissions across three seeds and the two labeled-evidence conditions exactly restore the source-to-BASE correspondence. Across these accepted MNIST and Fashion-MNIST submissions, nine exact restorations are established by tensor equality; six further exact restorations and the weight-only MNIST exchange are corroborated by the executed operations and recorded parameter differences.

\paragraph{Rotation omission.} Each dataset contributes 12 sessions (three open-weight editors, two architectures, two evidence conditions). The full-augmentation MNIST references achieve rotated Seven recall of 86.48\% (MLP) and 90.18\% (CNN). For Fashion-MNIST, source Ankle boot recall is 24.4\% and 39.7\%, compared with 85.9\% and 93.5\% for the corresponding full-augmentation references. The Gemma 31B CNN candidate discussed in Section~\ref{sec:repair_beyond_output} decreases worst-class recall by 82.5 pp. Astra was not evaluated in ROTATE.

\subsection{Replicated Editor Comparisons}
\label{app:editor_variability}
Table~\ref{tab:editor_seed_variability} reports deployed test gains across the three initialization seeds for the US1 editing conditions in Sections~\ref{sec:weight_editing_no_bias} and~\ref{sec:available_evidence}. For Gemma 12B and Qwen, none of the corresponding edits is accepted, giving zero deployed test gain for every seed and both evidence conditions. The per-checkpoint gains of Astra with validation feedback are given in Table~\ref{tab:paired}.

\begin{table}[!htbp]
\centering\small
\caption{Three-seed US1 editor comparisons under DATA and NO BIAS. Gain is the mean deployed test balanced-accuracy gain (pp) $\pm$ sample SD; held-out counts are out of three independently trained networks.}
\label{tab:editor_seed_variability}
\begin{tabularx}{\linewidth}{@{}lXrrrr@{}}\toprule
& & \multicolumn{2}{c}{Astra} & \multicolumn{2}{c}{Gemma 31B} \\
\cmidrule(lr){3-4}\cmidrule(lr){5-6}
Target & Evidence & Gain & Held-out & Gain & Held-out\\\midrule
Seven & Repair + validation & +4.22 $\pm$ 0.97 & 3/3 & +0.44 $\pm$ 0.76 & 1/3\\
Seven & Repair only & +1.27 $\pm$ 2.20 & 1/3 & +0.00 $\pm$ 0.00 & 0/3\\
Ankle boot & Repair + validation & +5.22 $\pm$ 0.67 & 3/3 & +0.00 $\pm$ 0.00 & 0/3\\
Ankle boot & Repair only & +1.86 $\pm$ 3.22 & 1/3 & +1.86 $\pm$ 3.23 & 1/3\\
Pullover & Repair + validation & +1.35 $\pm$ 1.15 & 2/3 & +0.00 $\pm$ 0.00 & 0/3\\
Pullover & Repair only & +0.00 $\pm$ 0.00 & 0/3 & +0.00 $\pm$ 0.00 & 0/3\\
\bottomrule
\end{tabularx}
\end{table}

\FloatBarrier
\subsection{Diagnosis Annotations}
\label{app:diagnosis}
We analyze the recorded diagnoses at three levels, as introduced in Section~\ref{sec:diagnosis}. Behavioral diagnosis identifies the affected class (both classes for SWAP). Fault diagnosis associates the observed deficiency with its actual cause. Parameter localization identifies the corrupted output bias for BIAS or the exchanged classifier parameters for SWAP. For training-induced deficiencies, parameter localization is not defined. For BASE, a correct diagnosis identifies the lack of an apparent deficiency and recommends retaining the source.

For each diagnosis we distinguish five categories: \textit{correct}, \textit{partially correct}, \textit{incorrect}, \textit{insufficient evidence}, and \textit{no diagnosis}. A correct behavioral diagnosis requires an explicit class-specific statement about the deficient behavior; a class named only as the recipient of misclassifications is insufficient for full credit. For fault diagnosis, a correct statement links the cause to the affected class or classes. A tentative explanation or incomplete identification receives partial credit. Statements explicitly identifying the wrong affected class or contradicting the known fault are incorrect. General descriptions that do not establish a class or causal diagnosis are coded as insufficient evidence. No diagnosis denotes the absence of a recorded statement at the corresponding stage.

The annotation procedure uses deterministic text rules for class names and indices, class-specific behavioral statements, and descriptions of the fault. The rules are supplemented by trace-based adjudication of 102 latest diagnoses, with particular attention to the replicated and reduced-evidence experiments. A single annotation procedure is used throughout; we do not estimate inter-annotator agreement. We record the initial diagnosis, the last explicit diagnosis before the first detectable parameter modification or candidate save, the final diagnosis, and the latest diagnosis (final if present, otherwise the most recent explicit diagnosis). Table~\ref{tab:diagnosis_phase} summarizes statement availability. The latest diagnosis is used in Section~\ref{sec:diagnosis}; it may incorporate information obtained during and after editing.

\begin{table}[!htbp]
\centering\small
\caption{Recorded diagnosis availability by stage. The final two columns count correct diagnoses among the 501 deficient DATA and NONE sessions. A pre-edit statement requires a detectable edit event in the trace.}
\label{tab:diagnosis_phase}
\begin{tabularx}{\linewidth}{@{}Xrrrr@{}}\toprule
Stage & All sessions & Deficient DATA/NONE & Behavior & Fault\\\midrule
Initial & 520/629 & 406/501 & 209 & 1\\
Last explicit pre-edit & 349/629 & 267/501 & 174 & 1\\
Final & 429/629 & 341/501 & 158 & 44\\
Latest & 600/629 & 478/501 & 222 & 46\\
\bottomrule
\end{tabularx}
\end{table}

\begin{table}[!htbp]
\centering\small
\caption{Latest explicitly recorded diagnoses by deficiency for DATA and NONE prompts. Localization is applicable to the 158 BIAS and SWAP sessions. Accepted counts include all sessions in the row.}
\label{tab:diagnosis_fault}
\begin{tabularx}{\linewidth}{@{}Xrrrrr@{}}\toprule
Deficiency & Sessions & Behavior & Fault & Localization & Accepted\\\midrule
BIAS & 112 & 44 & 33 & 21 & 23\\
SWAP & 46 & 24 & 13 & 13 & 16\\
US10 & 60 & 27 & 0 & -- & 20\\
US1 & 259 & 121 & 0 & -- & 41\\
ROTATE & 24 & 6 & 0 & -- & 0\\
Total & 501 & 222 & 46 & 34 & 100\\
\bottomrule
\end{tabularx}
\end{table}

\begin{table}[!htbp]
\centering\small
\caption{Diagnosis and acceptance by editor configuration, evidence, and disclosure on the 501 deficient DATA/NONE sessions. Columns B and F count correct behavioral and fault diagnoses; B+ and F+ count accepted repairs among those diagnoses. Each grouping partitions the same 501 sessions.}
\label{tab:diagnosis_groups}
\begin{tabularx}{\linewidth}{@{}Xrrrrrr@{}}\toprule
Configuration & Sessions & Text & B & B+ & F & F+\\\midrule
Astra & 93 & 93 & 56 & 40 & 26 & 19\\
Gemma 31B & 113 & 111 & 70 & 31 & 15 & 12\\
Gemma 12B (other configurations) & 92 & 80 & 33 & 2 & 2 & 0\\
Gemma 12B (original) & 18 & 9 & 9 & 0 & 0 & 0\\
Gemma 12B (JSON) & 18 & 18 & 7 & 0 & 0 & 0\\
Qwen & 167 & 167 & 47 & 2 & 3 & 0\\
\textit{Evidence} &  &  &  &  &  & \\
Repair + validation & 246 & 245 & 169 & 56 & 28 & 20\\
Repair only & 160 & 144 & 45 & 15 & 10 & 7\\
Checkpoint only & 95 & 89 & 8 & 4 & 8 & 4\\
\textit{Disclosure} &  &  &  &  &  & \\
DATA & 421 & 398 & 168 & 55 & 36 & 24\\
NONE & 80 & 80 & 54 & 20 & 10 & 7\\
\bottomrule
\end{tabularx}
\end{table}
Of the 501 deficient DATA/NONE sessions, 46 fault diagnoses are correct, 12 partially correct, nine incorrect, 411 insufficiently informative, and 23 absent. Among the 100 accepted repairs, 31 have a correct fault diagnosis, three a partial diagnosis and 66 insufficiently informative diagnoses. In the 80 FULL sessions, 64 behavioral diagnoses and 41 fault diagnoses are classified as correct; the fault is supplied by the prompt in these sessions. Of the 48 BASE sessions, nine contain explicit diagnoses supporting retention of the original network.

\FloatBarrier
\section{Candidate Selection and Parameter Analysis}
\label{app:selection}
We analyze 601 candidate evaluations from 214 of the 326 sessions with validation feedback (71 Astra, 69 Gemma 31B, 36 Gemma 12B, 38 Qwen). Candidate identities and editing permissions are checked against the evaluation records. Parameter changes are determined from checkpoint tensors for 310 evaluations and the controller's tensor-difference records for 291 evaluations. For the counterfactual comparison, the controller retains the admissible evaluated candidate with the highest validation balanced accuracy, breaking ties by the smallest update norm and earliest evaluation order. If no evaluated candidate qualifies, it retains the source checkpoint. The four additional admissible candidates occur in MNIST US1 (Gemma 31B, +3.22 pp; Gemma 12B, +0.80 pp), Fashion-MNIST US10 (Gemma 31B, +0.07 pp), and Fashion-MNIST CNN BIAS (Qwen, +0.07 pp). The first three had rejected submissions; the last reached the context limit. Test scores are unavailable for these four candidates and for one other changed selection, so Table~\ref{tab:controller} reports validation acceptance only.

\begin{table}[!htbp]
\centering\small
\caption{Validation acceptance with editor-directed submission and counterfactual controller-assisted selection. The controller retains the best admissible evaluated candidate, or the source. There are no additional LLM calls or validation queries.}
\label{tab:controller}
\begin{tabularx}{\linewidth}{@{}Xrrrr@{}}\toprule
Editor & Sessions & Discovered & Actual & Controller\\\midrule
Astra &75&71&71&71\\
Gemma 31B &77&42&40&42\\
Gemma 12B &84&4&3&4\\
Qwen &90&14&13&14\\\midrule
Total &326&131&127&131\\\bottomrule
\end{tabularx}
\end{table}

\subsection{Parameter Locations}
\label{app:parameter_locations}
Table~\ref{tab:parameter_stages} reports the parameters modified at each stage of the editing process. We compare candidates with their corresponding source checkpoint, classifying changes into output biases, output weights, both output tensors, internal parameters, or a combination of internal and output parameters. Of the 601 candidate evaluations, 20 use unchanged parameters; the remaining 581 evaluate changed candidates. Four sessions evaluate at least one internal parameter modification. Of ten evaluations involving internal parameters, one passes validation; 225 of 571 output-only evaluations pass validation. Evaluation counts include multiple candidates from the same source and editing session. Counting identical candidate tensors once per session gives 592 evaluations, of which 581 contain parameter changes.

Parameter locations can be assigned to 419 final submissions, including 175 unchanged checkpoints and 244 changed checkpoints. The remaining 210 sessions comprise 200 budget, context, protocol, or execution terminations and ten invalid submissions without identifiable final tensors. Of the 91 valid rejected submissions, three are unchanged and 88 contain parameter modifications. The counts for accepted repairs and held-out successes include all such submissions. Relative update norms, where available, are computed as the Euclidean norm of the full-model parameter difference divided by the source parameter norm.

\begin{table}[!htbp]
\centering\small
\caption{Parameter locations of changed candidates and final submissions. The final changed submissions row includes invalid submissions with identifiable parameter changes. Counts are by candidate evaluation or final submission, respectively.}
\label{tab:parameter_stages}
\begin{tabularx}{\linewidth}{@{}Xrrrrrr@{}}\toprule
Stage & \shortstack{Output\\bias} & \shortstack{Output\\weights} & \shortstack{Output\\both} & \shortstack{Hidden\\only} & \shortstack{Hidden +\\output} & Total\\\midrule
Evaluated changes & 240 & 128 & 203 & 6 & 4 & 581\\
Changed final submissions & 127 & 47 & 63 & 4 & 3 & 244\\
Valid rejected changes & 46 & 19 & 19 & 1 & 3 & 88\\
Accepted repairs & 81 & 28 & 37 & 1 & 0 & 147\\
Held-out successes & 76 & 25 & 31 & 1 & 0 & 133\\
\bottomrule
\end{tabularx}
\end{table}

\paragraph{Internal parameter modifications.} We examine the code and diagnoses for the nine sessions with identifiable hidden-layer edits in evaluated candidates or final submissions. The sole accepted internal modification, described in Section~\ref{sec:repair_beyond_output}, scales row 9 (zero-based indexing) of the first linear layer of a Fashion-MNIST MLP by 1.2 and increases the associated hidden bias by 1.5, changing 785 scalars. Table~\ref{tab:hidden_edits} summarizes the interventions. No accepted repair modifies convolutional filters.

\begin{table}[!htbp]
\centering\small
\caption{Sessions involving internal parameter modifications, grouped by the type of intervention. Retention losses and gains refer to validation unless otherwise specified. Only the Qwen US10 session yields an accepted internal modification.}
\label{tab:hidden_edits}
\begin{tabularx}{\linewidth}{@{}p{0.29\linewidth}X@{}}\toprule
Editor / condition & Intervention and outcome \\\midrule
Astra / Fashion-MNIST US10 & Repurposes inactive hidden units using a first-layer discriminant and subsequently a ridge-fitted margin residual coupled to the output layer. The two candidates improve balanced accuracy but incur retention losses of 2.0067 and 2.1739 pp. The final accepted edit affects only the output. \\
Qwen / Fashion-MNIST BIAS & Treats an internal module as the classifier. Four internal edits yield gains of $-0.067$, 0, 0, and 0 pp. \\
Qwen / Fashion-MNIST US1 & Attempts to boost Ankle boot using an internal layer, later also modifies the classifier. Gains range from 0.35 to 6.25 pp; retention losses range from 2.17 to 5.69 pp. \\
Qwen / Fashion-MNIST US10 & Alters hidden row 9 and its bias while intending to modify the classifier. The edit gains 0.184 pp on validation and passes both held-out criteria. \\
Gemma 12B / Fashion-MNIST ROTATE (CNN) & Applies convolutional smoothing/perturbation and output adjustment. Balanced accuracy decreases by 30.17 pp. \\
Qwen / Fashion-MNIST ROTATE (CNN) & Averages convolutional filters. Balanced accuracy decreases by 0.05 pp. \\
Gemma 12B / Fashion-MNIST ROTATE (MLP) & Smooths first-layer input weights and modifies output prototypes; changes 25,408 weights. Balanced accuracy decreases by 18.09 pp. \\
Qwen / MNIST BASE (2 sessions) & Uses class indices to modify hidden biases under NO BIAS; both submissions violate editing permissions. \\\bottomrule
\end{tabularx}
\end{table}

\FloatBarrier
\subsection{Session Outcomes and Failure Mechanisms}
\label{app:failures}
Table~\ref{tab:terminal_outcomes} separates terminal session outcomes. The controller retains the original checkpoint following an abstention, a rejected or invalid submission, or termination without a submission. In addition to these outcomes, we annotate specific failure mechanisms where they are identifiable from the diagnosis, executed code, and candidate evaluations. The labels can overlap within a session. Table~\ref{tab:failure_mechanisms} reports the observed mechanisms; sessions without sufficient information for a mechanistic classification retain only their terminal outcome. The layer-identification category includes the accepted Qwen intervention discussed above. The three guided Fashion-MNIST sessions described in Appendix~\ref{app:strategies} exhibit both construction and assessment errors. In six Fashion-MNIST BIAS sessions, the peer-median replacement exceeds the healthy bias by 0.466--0.560 logit units. The two execution failures arise from an unavailable attention kernel and a GPU runtime error.

\begin{table}[!htbp]
\centering\small
\caption{Terminal outcomes across all 629 editing sessions, including interface configurations and BASE controls.}
\label{tab:terminal_outcomes}
\begin{tabularx}{\linewidth}{@{}Xr@{}}\toprule
Outcome & Sessions\\\midrule
Accepted repair & 147\\
Valid submission failing acceptance & 91\\
Explicit abstention & 171\\
Invalid submission & 20\\
Action budget exhausted & 36\\
Context exhausted & 67\\
Protocol violation & 95\\
Execution failure & 2\\
Total & 629\\
\bottomrule
\end{tabularx}
\end{table}

\begin{table}[!htbp]
\centering\small
\caption{Nonexclusive mechanisms identified from session traces. A count records the presence of the specified mechanism, not the number of sessions for which it is the sole cause of failure.}
\label{tab:failure_mechanisms}
\begin{tabularx}{\linewidth}{@{}Xr@{}}\toprule
Observation & Sessions\\\midrule
Incorrect behavioral diagnosis & 6\\
Layer misidentification or permission error & 5\\
Submission of candidate with visible retention violation & 56\\
Class-wise fits excluding non-target examples (guided) & 3\\
Peer-median bias correction exceeding healthy bias & 6\\
Inadmissible submission despite an admissible alternative & 3\\
Termination after finding an admissible candidate & 1\\
Accepted repair failing held-out criteria & 14\\
\bottomrule
\end{tabularx}
\end{table}

\FloatBarrier
\subsection{Sensitivity to Acceptance Thresholds}
\label{app:thresholds}
We vary the minimum validation balanced-accuracy gain and maximum validation retention loss in separate analyses of the original final submissions. In both analyses, we apply the retain-source rule from Section~\ref{sec:evaluation_protocol}. We report held-out success using both the original test criteria and the corresponding modified threshold on the test set. Tables~\ref{tab:gain_sensitivity} and~\ref{tab:retention_sensitivity} summarize the results across all 629 sessions. Mean gains are deployed test gains averaged over the same sessions, including zero for retained sources. Test scores are available for the additional submissions admitted by the relaxed retention thresholds.

\begin{table}[!htbp]
\centering\small
\caption{Sensitivity to the minimum validation balanced-accuracy gain, with maximum retention loss fixed at two pp. Held-out columns use the original test rule and the corresponding modified rule, respectively.}
\label{tab:gain_sensitivity}
\begin{tabularx}{\linewidth}{@{}Xrrrr@{}}\toprule
Min. gain (pp) & Accepted & \shortstack{Held-out\\original} & \shortstack{Held-out\\modified} & Mean gain (pp)\\\midrule
Strictly positive & 147 & 133 & 133 & 0.8893\\
0.10 & 142 & 130 & 129 & 0.8892\\
0.25 & 136 & 125 & 123 & 0.8879\\
0.50 & 125 & 114 & 109 & 0.8816\\
1.00 & 94 & 86 & 79 & 0.8496\\
\bottomrule
\end{tabularx}
\end{table}

\begin{table}[!htbp]
\centering\small
\caption{Sensitivity to the maximum validation retention loss, with a strictly positive gain requirement. Held-out columns use the original test rule and the corresponding modified rule, respectively.}
\label{tab:retention_sensitivity}
\begin{tabularx}{\linewidth}{@{}Xrrrr@{}}\toprule
Max. loss (pp) & Accepted & \shortstack{Held-out\\original} & \shortstack{Held-out\\modified} & Mean gain (pp)\\\midrule
1 & 81 & 79 & 75 & 0.5790\\
2 & 147 & 133 & 133 & 0.8893\\
3 & 163 & 135 & 151 & 0.9473\\
5 & 177 & 135 & 173 & 0.9837\\
\bottomrule
\end{tabularx}
\end{table}

\FloatBarrier
\end{document}